\RequirePackage{fix-cm}
\documentclass{article}
\pdfoutput=1

\usepackage{microtype}
\usepackage{graphicx}
\usepackage{subcaption}
\usepackage{booktabs}
\usepackage{multirow}
\usepackage{makecell}
\usepackage{enumitem}
\usepackage{bm}
\usepackage{tikz}
\usetikzlibrary{arrows.meta,positioning,shapes.geometric,calc,fit,backgrounds,decorations.pathreplacing}

\usepackage{hyperref}

\IfPackageAtLeastTF{hyperref}{2025-08-04}{}{\let\SavedHyperContentsLine\addcontentsline}
\usepackage[preprint]{icml2027}
\IfPackageAtLeastTF{hyperref}{2025-08-04}{}{\let\addcontentsline\SavedHyperContentsLine}
\hypersetup{pdfsubject={Preprint}}

\usepackage{amsmath}
\usepackage{amssymb}
\usepackage{mathtools}
\usepackage{amsthm}

\usepackage[capitalize,noabbrev]{cleveref}
\crefname{appendix}{Appendix}{Appendices}

\theoremstyle{plain}
\newtheorem{theorem}{Theorem}[section]

\theoremstyle{definition}
\newtheorem{proposition}[theorem]{Proposition}

\theoremstyle{remark}

\AddToHook{env/proposition/begin}{\crefalias{theorem}{proposition}}

\IfFileExists{glyphtounicode-cmex.tex}{}{%
  \pdfglyphtounicode{summationtext}{2211 FE01}
  \pdfglyphtounicode{summationdisplay}{2211 FE02}
  \pdfglyphtounicode{integraldisplay}{222B FE02}
  \pdfglyphtounicode{mapsto}{21A6}
  \pdfglyphtounicode{vextendsingle}{20D3}
  \pdfglyphtounicode{parenleftbig}{0028 FE01}
  \pdfglyphtounicode{parenrightbig}{0029 FE01}
  \pdfglyphtounicode{angbracketleftbig}{27E8 FE01}
  \pdfglyphtounicode{angbracketrightbig}{27E9 FE01}
  \pdfglyphtounicode{bracketleftbig}{005B FE01}
  \pdfglyphtounicode{bracketrightbig}{005D FE01}
  \pdfglyphtounicode{bracketleftbigg}{005B FE03}
  \pdfglyphtounicode{bracketrightbigg}{005D FE03}
}

\newcommand{\method}{\textsc{Unified-RUA}}

\DeclareMathOperator*{\argmax}{arg\,max}

\DeclareMathOperator{\spanop}{span}
\newcommand{\R}{\mathbb{R}}
\newcommand{\E}{\mathbb{E}}
\newcommand{\Prob}{\mathbb{P}}
\newcommand{\KL}{D_{\mathrm{KL}}}

\newcommand{\sothree}{\mathfrak{so}(3)}
\newcommand{\Simplex}{\Delta}
\newcommand{\Vocab}{\mathcal{V}}
\newcommand{\Anchors}{\mathcal{A}}
\newcommand{\LangVocab}{\Vocab_{\mathrm{lang}}}

\newcommand{\norm}[1]{\left\lVert #1 \right\rVert}
\newcommand{\abs}[1]{\left\lvert #1 \right\rvert}
\newcommand{\inner}[2]{\left\langle #1, #2 \right\rangle}

\newcommand{\tokbox}{\texttt{<|box\_start|>}}
\newcommand{\tokthink}{\texttt{<think>}}
\newcommand{\tokethink}{\texttt{</think>}}
\newcommand{\toktcall}{\texttt{<tool\_call>}}

\newcommand{\toktresp}{\texttt{<tool\_response>}}
\newcommand{\tokimend}{\texttt{<|im\_end|>}}

\newcommand{\ruaLibSpat}{97.8\%}
\newcommand{\ruaLibObj}{97.4\%}
\newcommand{\ruaLibGoal}{94.8\%}
\newcommand{\ruaLibTen}{91.6\%}
\newcommand{\ruaLibAvg}{95.4\%}

\newcommand{\ruaDirectChunkMs}{94.1}
\newcommand{\ruaDirectChunkMean}{94.2}

\newcommand{\ruaAdaptChunkPfi}{95.0}
\newcommand{\ruaAdaptChunkMean}{204.2}

\newcommand{\ruaSelfCorr}{95.0\%}

\newcommand{\ruaTwinMae}{6.71}
\newcommand{\ruaTwinRollback}{100.0\%}

\newcommand{\ruaCvBench}{87.3}
\newcommand{\ruaRwQa}{69.9}
\newcommand{\ruaWhereP}{66.0}
\newcommand{\ruaMmmu}{49.7}
\newcommand{\ruaErqa}{44.0}
\newcommand{\ruaSpatVqa}{92.0}
\newcommand{\ruaToolEval}{96.7}
\newcommand{\ruaLeakage}{0.000\%}

\icmltitlerunning{Unified-RUA: Unifying Multimodal Reasoning and Continuous Trajectory Generation}

\begin{document}

\twocolumn[{
  \icmltitle{Unified-RUA: Unifying Multimodal Reasoning and\texorpdfstring{\\}{ }Continuous Trajectory Generation in a Robot-Use Agent}

  \icmlsetsymbol{equal}{*}
  \icmlsetsymbol{corr}{\ensuremath{\dagger}}
  \ifdefined\ispreprint\vspace*{-\baselineskip}\fi
  \begin{icmlauthorlist}
    \icmlauthor{Dijia Zhan}{equal,scut}
    \icmlauthor{Zhuo Li}{equal,cuhk}
    \icmlauthor{Songhua Yang}{equal,whu}
    \icmlauthor{Xuemiao Xu}{corr,scut}
    \icmlauthor{Jie Tang}{corr,scut}
  \end{icmlauthorlist}

  \icmlaffiliation{scut}{South China University of Technology, Guangzhou, China}
  \icmlaffiliation{cuhk}{The Chinese University of Hong Kong, Hong Kong, China}
  \icmlaffiliation{whu}{Wuhan University, Wuhan, China}

  \icmlkeywords{Robot-Use Agents, Vision-Language Models, Continuous Trajectory Generation, Robotic Manipulation, Multimodal Reasoning, Tool Use}

  \vskip 0.06in
  \begin{center}
    \captionsetup{type=figure}
    \includegraphics[width=\textwidth]{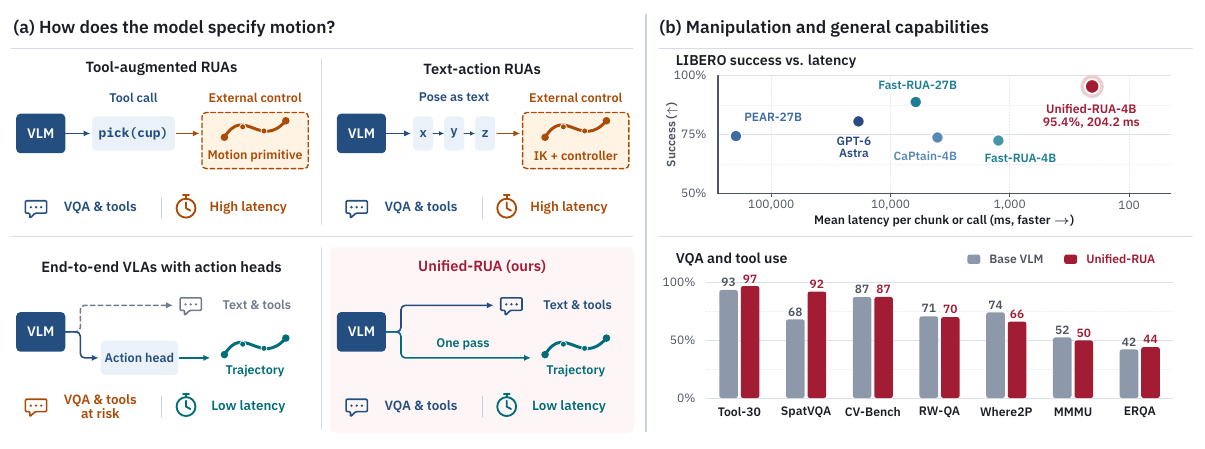}
    \vspace{-0.12in}
    \captionof{figure}{\textbf{\method{} unifies multimodal reasoning, tool use, and continuous trajectory generation.}
    \textbf{(a)} Tool-augmented and text-action RUAs delegate motion execution to external controllers. End-to-end VLAs can generate trajectories directly, but training an action head can impair visual question answering (VQA) and tool use. \method{} uses the same VLM for text, tool calls, and single-pass trajectory decoding. Latency labels illustrate the configurations studied in \cref{sec:experiments}.
    \textbf{(b)} The top plot compares \textsc{LIBERO} success against mean latency per call (prior RUAs) or per trajectory chunk (\method{}). The bottom plot compares \method{} with its base VLM on VQA and tool use.}
    \label{fig:teaser}
  \end{center}
  \vskip 0.04in
}]

\makeatletter
\ificmlshowauthors
  \gdef\icmlcorrespondingauthor@text{Xuemiao Xu, Jie Tang}
\else
  \gdef\icmlcorrespondingauthor@text{Anonymous Authors}
\fi
\makeatother
\printAffiliationsAndNotice{\textsuperscript{*}Equal contribution, \textsuperscript{$\dagger$}Corresponding authors. }

\begin{abstract}
Robot-use agents (RUAs) let general-purpose vision-language models (VLMs) operate physical robots. Many RUAs express motion through tool calls or generate target poses one token at a time. These interfaces make it difficult to update motion quickly from visual feedback. We introduce \method{}, a pretrained VLM that combines multimodal reasoning, tool use, and continuous trajectory generation without a separate action head or an external 3D perception or inverse kinematics pipeline.
Its \emph{unified output interface} decodes a trajectory chunk in one forward pass through a dedicated sub-vocabulary of the frozen language head. The model masks these action tokens when generating text or tool calls.
In the \emph{unified generation stream}, greedy decoding of the first token determines whether the model acts immediately or deliberates. When deliberation is needed, the model reuses the cached prefix to reason and call tools before generating the next trajectory.
After a single stage of offline supervised fine-tuning, \method{}-4B achieves higher manipulation success and lower latency than the evaluated tool-augmented and text-action RUAs. It also performs interactive pick-and-place zero-shot in unseen scenes and retains visual question answering and tool use across $4{,}933$ evaluation items, with no action-token leakage.%
\ifdefined\ispreprint
  \space The project page and demos are available at%
  \space{\urlstyle{same}\mbox{\url{https://altman-conquer.github.io/unified-rua/}}}%
\fi
\end{abstract}

\section{Introduction}
\label{sec:intro}

\begin{figure*}[t]
  \centering
  \includegraphics[width=\textwidth]{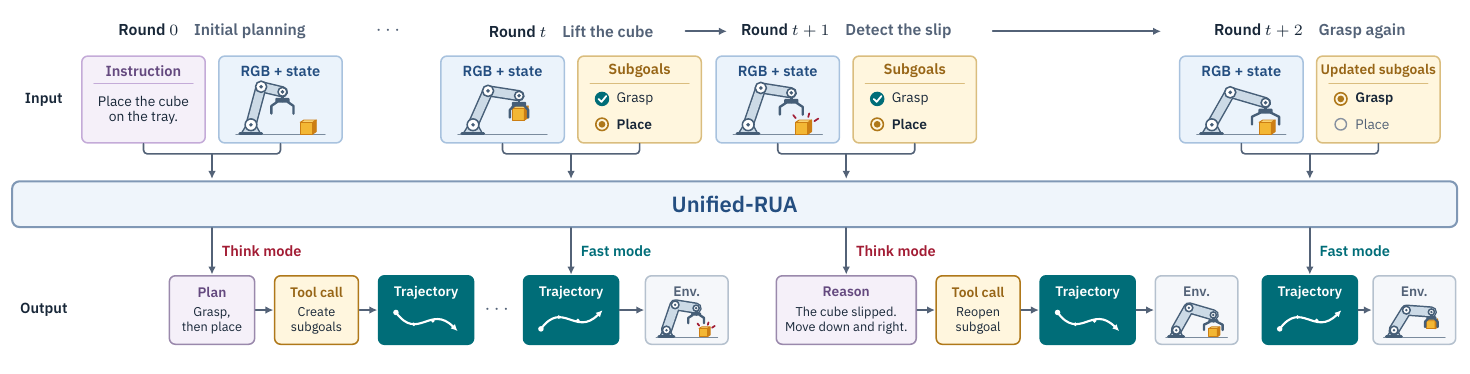}
  \caption{\textbf{Planning and recovery in \method{}.}
  In this illustrative episode, the model writes an initial grasp-and-place plan and generates its first trajectory. After several omitted turns, it lifts the cube in Fast mode. When the cube slips, the model enters Think mode, describes the corrective motion, reopens the grasp subgoal, and generates a new trajectory. It resumes Fast mode on the next turn.}
  \label{fig:workflow}
\end{figure*}

Robot-use agents (RUAs) draw on the visual understanding, reasoning, and tool-use capabilities of general-purpose vision-language models (VLMs) to operate robots~\cite{tang2026pear,fan2026captain,guo2026fastrua}. We group existing RUAs (\cref{fig:teaser}(a), top row) into two categories according to how the VLM specifies motion.

\emph{Tool-augmented RUAs} generate code or call perception and motion primitives. This interface lets the model compose operations and use execution feedback to choose its next command, as in \textsc{Code-as-Policies}~\cite{liang2023codeaspolicies}, \textsc{Uni-Robot-Agent}~\cite{yuan2026unirobotagent}, and \textsc{CaPtain}~\cite{fan2026captain}. \textsc{Fast-RUA}~\cite{guo2026fastrua} uses a dedicated 3D perception tool and shortens model responses to issue tool calls in under a second. The motion primitive determines how each command is executed and when the VLM can revise it.

\emph{Autoregressive text-action RUAs} specify a target pose or pose increment as a sequence of numeric text tokens. Examples include the \textsc{GPT-6 Astra} policy evaluated on RoboDojo~\cite{zhang2026gpt6astra}, the agent trained with \textsc{PEAR}~\cite{tang2026pear}, and \textsc{EASG}~\cite{yi2026easg}. The VLM selects the motion target from visual observations, and inverse kinematics (IK) and a robot controller execute it. Each update requires decoding a complete target. In the configurations compared here, this takes $18.6$--$198$\,s per call (\cref{tab:main_results}), limiting how often the model can respond to new observations.

Both interfaces leave the motion between successive decisions to an external execution layer. Conversely, end-to-end vision-language-action (VLA) policies (\cref{fig:teaser}(a), bottom left) generate continuous trajectories from visual input, yet naively internalizing continuous control degrades agentic capabilities: attaching unpretrained external action heads onto a VLM induces backbone feature drift~\cite{kumar2022fine,driess2025insulation} that collapses open-ended VQA and tool calling, whereas unmasked full-vocabulary action-token fine-tuning suppresses natural-language probabilities~\cite{vlm2vla2026,zhou2025chatvla}---sacrificing the multimodal reasoning brain that defines an RUA. At root, prior works fail to reconcile agentic intelligence with continuous control because \emph{continuous trajectory generation is not native to the VLM itself}: outsourcing motion to external 3D/IK pipelines splits reasoning and control across inside-model and outside-model loops, whereas grafting heterogeneous action heads distorts language features. \emph{Only when continuous trajectories are decoded natively from the VLM's own frozen LM head---without external 3D/IK pipelines or external action heads---can open-world multimodal reasoning and high-frequency continuous trajectory control be genuinely unified within the same output interface and the same generation stream.} Based on this principle, we introduce \textbf{\method{}}, a self-contained Robot-Use Agent (\cref{fig:teaser}(a), bottom right).

When the cube slips in \cref{fig:workflow}, \method{} revises its subgoals and generates a corrective trajectory in the same turn. On the next turn, the same VLM generates a trajectory directly, without producing any text. \Cref{fig:architecture} shows the two mechanisms that enable this switch.
(1) \textbf{Unified Output Interface via Language-Insulated Parallel Trajectory Decoding} (\cref{sec:spectral}, \cref{fig:architecture}(a)), enabling token-by-token text/tool output and single-pass continuous trajectories to coexist losslessly inside one frozen LM head. With complementary \emph{logit masking} over a reserved \emph{action sub-vocabulary}, \emph{parallel action queries} predict gripper transitions and motion coefficients in \emph{one forward pass} ($0$ autoregressive action steps, $0.000\%$ action-token leakage). The coefficients, trained with \emph{two-hot} targets, synthesize \emph{orthogonal Legendre trajectories}~\cite{canuto2006spectral} in the chunk-initial local TCP frame without periodic cosine boundary jumps.
(2) \textbf{Unified Generation Stream via Adaptive Reasoning-and-Control Routing} (\cref{sec:routing}, \cref{fig:architecture}(b)), enabling autonomous switching and progress tracking inside one deterministic closed-loop stream. Proving that greedy decoding ($\mathrm{temp}=0$) subjects empty thinking blocks ($\tokthink\tokethink$) to severe \emph{empty-think probability dilution}, we introduce \emph{first-token greedy routing} with \emph{explicit subgoal tracking} over \emph{prefix KV-cache reuse}: \method{} averages \ruaAdaptChunkMean{}\,ms/chunk across full episodes---with the $88.3\%$ smooth cruising chunks executing at a median of just \ruaAdaptChunkPfi{}\,ms/chunk---awakening compact reasoning and \emph{online self-correction} only at subgoals or visual-state conflicts, trained in one offline SFT stage with lightweight training-only anti-shortcut regularization.

In summary, \method{} advances Robot-Use Agents beyond external-tool and autoregressive text-action bottlenecks into a self-contained generalist controller, suggesting that fast continuous trajectory control (System~1) and deliberate multimodal tool reasoning (System~2) can be unified natively within a single frozen-head VLM. Our main contributions are:
\begin{itemize}[leftmargin=1.4em,itemsep=0.5pt,topsep=1pt]
  \item \textbf{Unified Output Interface (\cref{sec:spectral,prop:spectral}):} Language-insulated parallel trajectory decoding inside a frozen LM head, yielding $0.000\%$ action-token leakage, single-pass non-periodic Legendre trajectories, and $\mathcal{O}(1)$-pass bimanual scaling.
  \item \textbf{Unified Generation Stream (\cref{sec:routing,prop:dilution,alg:neat_loop}):} Formal characterization of $\mathrm{temp}=0$ empty-think probability dilution and adaptive reasoning-and-control routing interleaving zero-text $20$\,Hz servoing, prefix-KV online self-correction, and general VQA/tools.
  \item \textbf{Empirical Advances (\cref{sec:experiments}):} A single 4B \method{} model outperforms prior RUAs (\textsc{Fast-RUA}, \textsc{GPT-6 Astra}, \textsc{PEAR-27B}, \textsc{EASG-0.8B}, \textsc{CaPtain}) in single-arm (\textsc{LIBERO} \ruaLibAvg{}) and bimanual accuracy and $20$\,Hz real-time chunk latency (\ruaAdaptChunkMean{}\,ms/chunk episode mean; \ruaAdaptChunkPfi{}\,ms/chunk cruising $p_{50}$), leads zero-shot unseen real-time pick-and-place and online self-correction (\ruaSelfCorr{}), and retains multimodal/tool capabilities across $4{,}933$ items (\ruaLeakage{} leakage).
\end{itemize}

\section{Related Work}
\label{sec:related}

\textbf{Motion Interfaces for Robot-Use Agents.}
\emph{Tool-Augmented RUAs} preserve VLM reasoning by casting manipulation as external code synthesis or tool invocation: \textsc{Code-as-Policies}~\cite{liang2023codeaspolicies}, \textsc{Uni-Robot-Agent}~\cite{yuan2026unirobotagent}, and \textsc{CaPtain}~\cite{fan2026captain} dispatch Python skills backed by external perception and IK planners (while \textsc{Pixel Code Policy}~\cite{jiang2026pixelcode} discovers fixed executable skill programs offline), and \textsc{Fast-RUA}~\cite{guo2026fastrua} compresses reasoning via SFT and online RL for ${\sim}1$\,s tool calls over dedicated RGB-D 3D perception tools. \emph{Autoregressive Text-Action RUAs}---\textsc{GPT-6 Astra}~\cite{zhang2026gpt6astra}, \textsc{PEAR}~\cite{tang2026pear}, and \textsc{EASG}~\cite{yi2026easg}---consume raw RGB (with optional robot state or TCP frame overlays) without 3D perception tools, yet still output autoregressive discrete text/JSON target poses for external open-loop IK ($18.6\text{--}198$\,s/call). As highlighted by \textsc{Embodied First Exam}~\cite{wang2026embodiedfirstexam}, multi-second text actions and open-loop external pipelines bottleneck real-time reactivity; \method{} internalizes single-pass continuous trajectories inside the frozen LM head from raw RGB.

\textbf{End-to-End Vision-Language-Action Policies.}
\emph{Action-Head VLAs} graft external MLP, diffusion~\cite{chi2023diffusion}, or flow-matching heads~\cite{black2024pi0,intelligence2025pi05,starvla2025} onto VLMs via parallel queries~\cite{zhao2023act,kim2025openvlaoft} (alongside standalone Legendre visuomotor flow policies such as \textsc{FLASH}, \citealp{flash2026legendre}; cf.~\citealp{gloeckle2024mtp}), risking backbone feature distortion~\cite{kumar2022fine} and open-VQA erosion unless dedicated insulation or co-training mechanisms are introduced~\cite{driess2025insulation,zhou2025chatvla}. \emph{Autoregressive Action-Token VLAs}---\textsc{RT-2}~\cite{brohan2023rt2}, \textsc{OpenVLA}~\cite{kim2024openvla}, $\pi_0$-\textsc{FAST}~\cite{pertsch2025fast}, \textsc{OAT}~\cite{liu2026oat}, \textsc{MolmoAct}~\cite{lee2025molmoact}, multi-scale frequency tokens in \textsc{MINT}~\cite{mint2026intent}, semantic action primitives in \textsc{nanoAstra}~\cite{guo2026nanoastra}, and natural-language actions in \textsc{VLM2VLA}~\cite{vlm2vla2026}---avoid external continuous heads, yet face multi-step autoregressive decoding latency, unmasked action-logit interference, or periodic DCT chunk-boundary jumps~\cite{pertsch2025fast}, all avoided by \method{}.

\textbf{Hybrid Thinking and Adaptive Reasoning-Control Architectures.}
Following rationale-augmented and reasoning LLMs (\textsc{Quiet-STaR}, \citealp{zelikman2024quietstar}; \textsc{DeepSeek-R1}, \citealp{deepseek2025r1}), hybrid and adaptive thinking methods---\textsc{Qwen3}~\cite{yang2025qwen3}, \textsc{Dualformer}~\cite{su2024dualformer}, \textsc{Thinkless}~\cite{fang2025thinkless}, and \textsc{AdaptThink}~\cite{zhang2025adaptthink}---skip redundant chains of thought via mode switches or stochastic sampling ($\mathrm{temp} > 0$), without addressing $\mathrm{temp} = 0$ empty-think probability dilution in deterministic control. In robotics, always-on chain-of-thought (\textsc{ECoT}, \citealp{zawalski2024ecot}) slows control below $1\text{--}2$\,Hz, motivating dual-system policies (\textsc{Helix}, \citealp{figure2025helix}; \textsc{GR00T N1}, \citealp{bjorck2025gr00tn1}; \textsc{FiS-VLA}, \citealp{chen2025fisvla}; \textsc{ChatVLA-2}, \citealp{zhou2025chatvla2}) and dynamic control-token switching (\textsc{OneTwoVLA}, \citealp{lin2025onetwovla}). Whereas prior adaptive embodied controllers rely on external action expert heads, \method{} achieves jitter-free first-token greedy routing and prefix-KV online self-correction inside a head-free frozen-LM-head RUA.

\section{Method: Unifying Multimodal Reasoning and Continuous Trajectory Generation}
\label{sec:method}

\begin{figure}[t]
  \centering
  \includegraphics[width=\columnwidth]{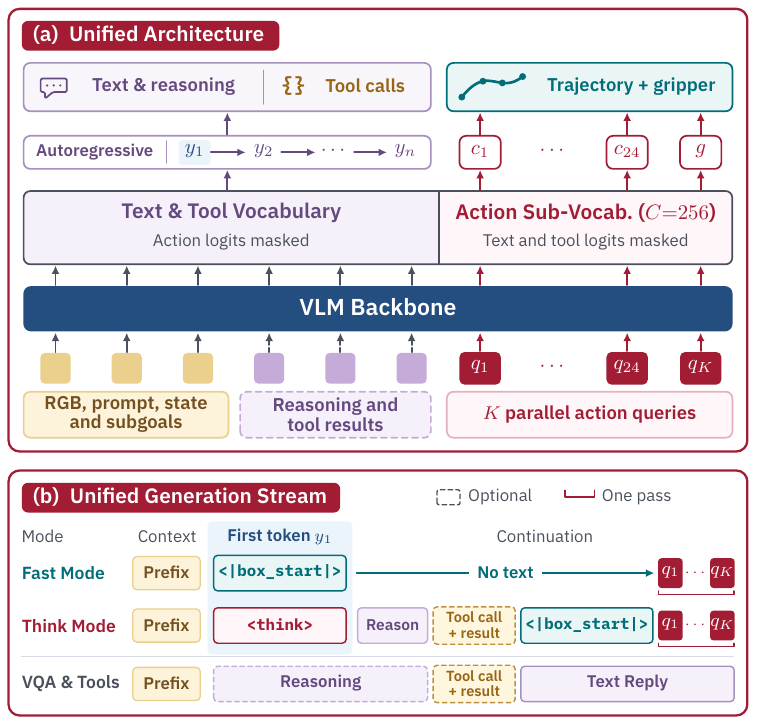}
  \caption{\textbf{\method{} architecture and generation stream.}
  \textbf{(a)} One VLM generates text autoregressively. Per arm, $K{=}25$ queries yield coefficients $c_{1:24}$ and gripper sequence $g$ in parallel.
  \textbf{(b)} On control turns, $y_1$ selects Fast ($\tokbox{}$) or Think ($\tokthink{}$). Both run $q_{1:K}$ after $\tokbox{}$.}
  \label{fig:architecture}
\end{figure}

Consider a pretrained VLM with backbone weights $\theta$, vocabulary $\Vocab$, and frozen LM head vectors $w_v \in \R^{d_{\mathrm{model}}}$ for $v\in\Vocab$. At turn $t$, the VLM takes RGB views $I_t$, prompt $x_{\mathrm{inst}}$, robot state $s_t$, and subgoals $\mathcal{M}_t$. Each hidden state $h \in \R^{d_{\mathrm{model}}}$ yields logits $\inner{w_v}{h}$. \method{} combines a \emph{unified output interface} (\cref{sec:spectral}, \cref{fig:architecture}(a)) with a \emph{unified generation stream} (\cref{sec:routing}, \cref{fig:architecture}(b)). We give proofs in \cref{app:proofs}.

\subsection{Unified Output Interface via Language-Insulated Parallel Trajectory Decoding}
\label{sec:spectral}

\begin{figure}[t]
  \centering
  \includegraphics[width=0.95\columnwidth]{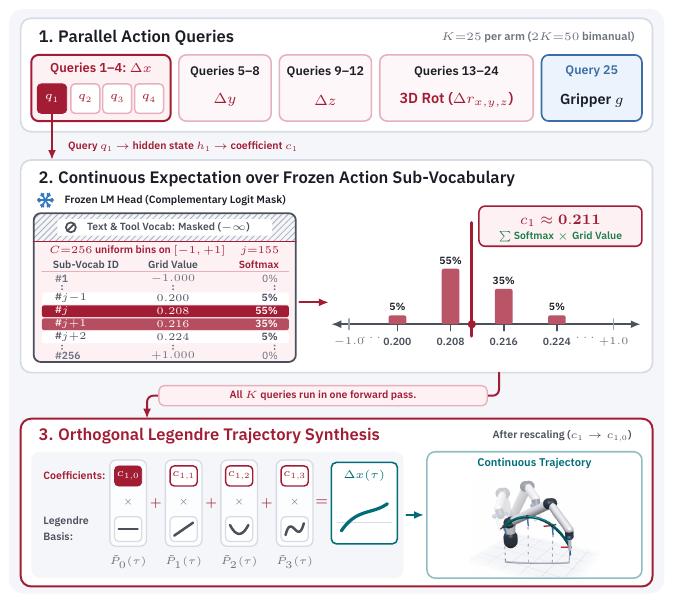}
  \vspace{-0.12in}
  \caption{\textbf{Unified Output Interface.}
  \textbf{(1)} For illustration, we group queries by coordinate and polynomial degree.
  \textbf{(2)} The first $6M$ yield coefficients $c_k$ by expectation over $C$ bins. The last controls the gripper.
  \textbf{(3)} The rescaled coefficients $c_{d,m}$ weight the Legendre polynomials for each coordinate.}
  \label{fig:spectral}
  \vspace{-0.04in}
\end{figure}

\textbf{Action Sub-Vocabulary, Logit Masking, and Two-Hot Distributional Decoding.}
We keep the tied embeddings and LM head frozen, avoiding both external action heads~\cite{kim2025openvlaoft,driess2025insulation} and full-vocabulary fine-tuning~\cite{kim2024openvla,pertsch2025fast}. We reserve an ordered \emph{action sub-vocabulary} $\Anchors=\{a_1,\ldots,a_C\}\subset\Vocab$ of $C=256$ rare singleton tokens disjoint from control and active language tokens. We select them greedily offline to minimize the projection of their frozen vectors onto the active-language subspace.

Complementary \emph{logit masking} (\cref{fig:spectral}, middle) sets logits on $\Anchors$ to $-\infty$ during text, reasoning, and tool generation, guaranteeing $0.000\%$ action-token leakage. At query $q_k$, we mask $\LangVocab\coloneqq\Vocab\setminus\Anchors$. The hidden state $h_k$ then gives
\begin{equation}
  q_\theta(j \mid h_k) = \frac{\exp(\inner{w_{a_j}}{h_k})}{\sum_{\ell=1}^{C} \exp(\inner{w_{a_\ell}}{h_k})},
  \quad 1 \le j \le C.
  \label{eq:subspace_softmax}
\end{equation}
On the grid $b_j=-1+(j-1)\Delta b$ with $\Delta b=2/(C-1)$, we predict $M=4$ coefficients per motion coordinate. Each normalized target $c_k^\star\in[b_j,b_{j+1}]$ assigns \emph{two-hot} cross-entropy weights $\lambda=(b_{j+1}-c_k^\star)/\Delta b$ and $1-\lambda$ to bins $j$ and $j+1$. We decode by expectation,
\begin{equation}
  c_k = \sum_{j=1}^{C} q_\theta(j \mid h_k)\, b_j,\qquad 1\le k\le 6M.
  \label{eq:twohot_decoding}
\end{equation}

\textbf{Parallel Action Queries.}
After $\tokbox{}$, we append \mbox{$K=6M+1=25$} queries $q_{1:K}$ per arm ($2K=50$ bimanual). Fixed placeholder tokens from $\Vocab$ differ by RoPE position~\cite{zhao2023act,kim2025openvlaoft}. The first $6M$ encode six motion coordinates. The last controls the gripper (\cref{fig:spectral}, top). No query requires a sampled action, so \emph{one cached causal forward pass} yields $h_{1:K}$ with no new parameters or autoregressive action steps.

\textbf{Orthogonal Legendre Trajectory Parameterization.}
Discrete IK targets lack motion profiles. The even-periodic extension of DCT-II~\cite{pertsch2025fast} induces velocity jumps at chunk boundaries. We represent each arm's relative 6-DoF motion $\xi(\tau) \in \R^3 \times \sothree$ in the chunk-initial local TCP frame. Time $\tau\in[-1,1]$ spans $T_w=0.40$\,s or $H=T_w f_s$ steps at rate $f_s$. For each coordinate $d=1,\ldots,6$, we project demonstrations onto the first $M$ orthonormal Legendre polynomials $\tilde P_m$~\cite{canuto2006spectral,flash2026legendre} and reconstruct motion as
\begin{equation}
  \begin{aligned}
    c_{d,m}^\star &= \int_{-1}^{1} \xi_d^\star(\tau)\tilde P_m(\tau)\,\mathrm{d}\tau, \\
    \xi_d(\tau) &= \sum_{m=0}^{M-1} c_{d,m}\tilde P_m(\tau).
  \end{aligned}
  \label{eq:legendre}
\end{equation}
For coordinate $d$ and degree $m=0,\ldots,M-1$, set \mbox{$k=(d-1)M+m+1$}. Rescaling $c_k$ in \eqref{eq:twohot_decoding} to physical units gives $c_{d,m}$ in \eqref{eq:legendre} (\cref{app:exp_details}). For example, $c_{1:4}$ determine $\Delta x(\tau)$ (\cref{fig:spectral}, bottom).

The last state $h_K$ predicts one of $16\times16=256$ initial-to-final gripper transitions. We train it with categorical cross-entropy. The transition indexed by $\argmax_j q_\theta(j\mid h_K)$ and state $s_t$ determine the gripper sequence $g$.

\begin{proposition}[Language Insulation and Zero-Bias Parallel Trajectory Decoding]
\label{prop:spectral}
Let $\LangVocab=\Vocab\setminus\Anchors$ and $C=\abs{\Anchors}\ll d_{\mathrm{model}}$. Suppose the frozen vectors $\{w_a\}_{a\in\Anchors}$ are linearly independent. Under \cref{eq:subspace_softmax,eq:twohot_decoding}, the following hold.
\begin{enumerate}[leftmargin=1.4em,itemsep=0.5pt,topsep=1.2pt]
  \item \textbf{Language Insulation:} For any differentiable $\mathcal{L}_{\mathrm{act}}(q_\theta(\cdot \mid h_k))$, $\partial \mathcal{L}_{\mathrm{act}} / \partial \inner{w_v}{h_k} = 0$ for all $v \in \LangVocab$, and $\nabla_{h_k}\mathcal{L}_{\mathrm{act}} \in \mathcal{T}_{\Anchors} \coloneqq \spanop\{w_{a_j} - w_{a_1}\}_{j=2}^C$. If $\norm{P_{\mathcal{T}_{\Anchors}} u}_2 \le \varepsilon \norm{u}_2$ for all $u = w_v - w_{v'}$ ($v, v' \in \LangVocab$), direct representation updates $\delta \in \mathcal{T}_{\Anchors}$ perturb relative language log-odds by at most $\mathcal{O}(\varepsilon)$.
  \item \textbf{Boundary-Free Decay and Zero Interior Bias:} For any non-periodic $\xi_d^\star \in H^r([-1,1])$ ($r \ge 1$), Legendre projection~\eqref{eq:legendre} satisfies $\|\xi_d^\star - \Pi_M \xi_d^\star\|_{L^2} \le C_r M^{-r}\|\xi_d^{\star(r)}\|_{L^2}$ without periodic endpoint constraints (unlike cosine series limited to $\mathcal{O}(M^{-3/2})$ $L^2$ and $\mathcal{O}(M^{-1})$ pointwise boundary error when $\xi_d^{\star\prime}(\pm 1) \neq 0$), and $\inf_{h_k \in \R^{d_{\mathrm{model}}}} \big|\sum_{j=1}^C q_\theta(j \mid h_k) b_j - c_k^\star\big| = 0$ for all continuous $c_k^\star \in [b_1, b_C]$ in $\mathcal{O}(1)$ forward passes.
\end{enumerate}
\end{proposition}

\subsection{Unified Generation Stream via Adaptive Reasoning-and-Control Routing}
\label{sec:routing}

\textbf{Temperature Dilemma, Empty-Think Probability Dilution, and First-Token Greedy Routing.}
Multi-step closed-loop control cannot rely on high-temperature sampling ($\mathrm{temp} = 1$), which randomly triggers redundant thought blocks across dozens of cruising chunks and randomly misses recovery on critical slip frames. Lowering temperature to deterministic greedy decoding ($\mathrm{temp} = 0$) eliminates control jitter, yet exposes $\tokthink\tokethink$ empty-think templates~\cite{yang2025qwen3,fang2025thinkless} to severe probability dilution: skipping thought concentrates all direct-control mass $1 - \alpha(x)$ onto $\tokethink{}$, whereas non-empty reasoning fragments $\alpha(x)$ across diverse opening words.

\begin{proposition}[Empty-Think Probability Dilution vs.\ First-Token Greedy Routing]
\label{prop:dilution}
Let $x$ denote the full control context $(I_t,x_{\mathrm{inst}},s_t,\mathcal M_t)$. Suppose the conditional policy at $x$ mixes direct trajectory control ($1 - \alpha(x)$) and non-empty deliberation ($\alpha(x) \in (0,1)$), whose opening words follow $\pi(w \mid x)$ over $\Vocab_{\mathrm{init}} \subseteq \LangVocab$ with effective branching factor $N_{\mathrm{eff}}(x) \coloneqq (\max_{w \in \Vocab_{\mathrm{init}}} \pi(w \mid x))^{-1} \ge 1$.
\begin{enumerate}[leftmargin=1.4em,itemsep=0.5pt,topsep=1.2pt]
  \item \textbf{Empty-Think Probability Dilution:} If every turn starts with $y_1 = \tokthink{}$ and direct control emits $y_2 = \tokethink{}$, greedy ($\argmax$) decoding skips deliberation whenever
  \begin{equation}
    \alpha(x) < \alpha_{\mathrm{empty}}^*(x) \coloneqq \frac{N_{\mathrm{eff}}(x)}{N_{\mathrm{eff}}(x) + 1}.
    \label{eq:dilution_threshold}
  \end{equation}
  For $N_{\mathrm{eff}}(x) = 10$, greedy decoding suppresses deliberation even at $\alpha(x) = 0.90$.
  \item \textbf{First-Token Greedy Routing:} Route directly at the first generated token $y_1$ between $y_1 = \tokbox{}$ (zero-text control) and $y_1 = \tokthink{}$ (non-empty reasoning/tools, $\Prob(y_2 = \tokethink{} \mid y_1 = \tokthink{}, x) = 0$). Greedy $\argmax$ at $y_1$ selects $\tokthink{}$ if and only if $\alpha(x) > 1/2$, recovering Bayes-optimal switching independently of $N_{\mathrm{eff}}(x)$ with zero wasted boundary tokens.
\end{enumerate}
\end{proposition}

\textbf{Prefix KV-Cache Reuse and Explicit Subgoal Tracking.}
Retaining full histories~\cite{tang2026pear} increases latency, while independent frames lose track of progress. \method{} carries compact subgoals $\mathcal M_t$ across chunks. Within a call, the decoder state $D$ holds the shared \emph{prefix KV-cache} and next-token logits (\cref{alg:neat_loop}, \cref{fig:architecture}(b)).

On control turns, the first token $y_1$ of the initial message selects Fast or Think mode (\cref{prop:dilution}). Fast mode emits $\tokbox{}$ immediately. Think mode opens with $\tokthink{}$ and a $4\text{--}32$-token observation $\mathbf z$. At subgoal transitions or when RGB contradicts the plan, the model can update subgoals via $\toktcall{}$ (\texttt{todo\_write} or \texttt{todo\_patch(reopen)}). An assistant message $\mathbf y=(y_1,\ldots,y_n)$ ends in $\tokbox{}$ for control or $\tokimend{}$ for a tool call or text reply. A reply can precede an action or stand alone, as in VQA.

A tool can update a working copy $\mathcal M$ of the subgoals. We append the tool result $r_{\mathrm{tool}}$ and assistant header to the same cache and continue decoding without repeating visual prefill. This continuation belongs to the same control turn. We allow one tool call per inference call ($R=1$). A second request triggers error handling with the original $\mathcal M_t$.

We train with $\mathcal L(\theta)=\mathcal L_{\mathrm{text}}+\mathcal L_{\mathrm{act}}$, adding masked causal text and tool cross-entropy over $\LangVocab$ to action cross-entropy over $\Anchors$ averaged over the $K$ queries per arm.

\begin{algorithm}[t]
  \caption{One inference call of \method{}}
  \label{alg:neat_loop}
  \small\raggedright
  \textbf{Inputs}\enspace RGB $I_t$, prompt $x_{\mathrm{inst}}$, robot state $s_t$, subgoals $\mathcal M_t$.\par
  \textbf{Model}\enspace VLM weights $\theta$, vocabulary $\Vocab$, action subset $\Anchors$.\par
  \textbf{Routing}\enspace On control turns, the first token $y_1$ selects Fast ($\tokbox{}$) or Think ($\tokthink{}$).\par
  \begin{algorithmic}[1]
    \STATE $D\gets\textsc{Prefill}_\theta(I_t,x_{\mathrm{inst}},s_t,\mathcal M_t)$ \hfill \textit{KV cache and logits}
    \STATE $\mathcal M\gets\mathcal M_t$ \hfill \textit{working subgoals}
    \FOR{$i=0,\ldots,R$ \textnormal{($i$ tool calls used, limit $R=1$)}}
      \STATE Decode $\mathbf y$ greedily over $\Vocab\setminus\Anchors$, updating $D$ at each step. Stop after $\tokbox{}$ or $\tokimend{}$.
      \IF{$\mathbf y$ ends in $\tokbox{}$}
        \STATE Append queries $q_{1:K}$ ($K=25$ per arm) to $D$. One cached pass yields hidden states $h_{1:K}$.
        \STATE Map $h_{1:24}$ to coefficients $c_{1:24}$ by \eqref{eq:subspace_softmax}--\eqref{eq:twohot_decoding}. Rescale and recover $\xi(\tau)$ for $\tau\in[-1,1]$ by \eqref{eq:legendre}.
        \STATE Decode gripper sequence $g$ from $h_K$ and $s_t$.
        \STATE \textbf{return} $(\xi(\tau),g)$ per arm, any reply text, and $\mathcal M$
      \ELSIF{$\mathbf y$ contains a tool call}
        \STATE \textbf{if} $i=R$ \textbf{then exit} to error handling with $\mathcal M_t$
        \STATE $(\mathcal M,r_{\mathrm{tool}})\gets\textsc{RunTool}(\mathbf y,\mathcal M)$ \hfill \textit{tool result}
        \STATE Extend $D$ with $r_{\mathrm{tool}}$ and the assistant header.
      \ELSE
        \STATE \textbf{return} the visible text of $\mathbf y$ and $\mathcal M$
      \ENDIF
    \ENDFOR
  \end{algorithmic}
\end{algorithm}

\section{Experiments}
\label{sec:experiments}

\begin{table*}[t]
  \caption{\textbf{Comparison of \method{} with prior Robot-Use Agents.} Only \method{} unifies raw-RGB perception, native continuous action chunking, and intact general capabilities without external 3D perception or open-loop IK pipelines, operating automatically at $\ge 20$\,Hz real-time latency (single PRO~6000 $\text{batch}{=}1$ mean chunk/call latency; `--': unreported; $^{\dagger}$standard \texttt{TP=1} vLLM without draft models, ${<}1{,}000$\,ms with 2-GPU \texttt{TP=2} + DFlash2 speculative decoding). General capabilities appear in \cref{fig:vlm_radar}.}
  \label{tab:main_results}
  \begin{center}
    {\small
    \setlength{\tabcolsep}{4.0pt}
    \begin{tabular*}{\textwidth}{@{\extracolsep{\fill}}llcccccc@{}}
      \toprule
      & & \multicolumn{4}{c}{\textbf{Unified RUA Capabilities}} & \textbf{\textsc{LIBERO}} & \textbf{Latency ($\downarrow$)} \\
      \cmidrule(lr){3-6}\cmidrule(lr){7-7}\cmidrule(lr){8-8}
      \textbf{Robot-Use Agent} & \textbf{Post-Training} & \makecell{Raw RGB\\(No 3D Tool)} & \makecell{No Ext.\\Code / IK} & \makecell{Continuous\\Chunking} & \makecell{General\\Capabilities} & \makecell{Success\\(\%) $\uparrow$} & \makecell{Chunk / Call\\Mean (ms)} \\
      \midrule
      \multicolumn{8}{@{}l}{\emph{Tool-Augmented RUAs}} \\
      \quad \textsc{CaPtain-4B} & SFT + Physics RL & $\times$ & $\times$ & $\times$ & \checkmark & 73.8 & $4{,}043$ \\
      \quad \textsc{Fast-RUA-4B} & Action + VQA SFT & $\times$ & $\times$ & $\times$ & \checkmark & 72.5 & $1{,}248$ \\
      \quad \textsc{Fast-RUA-27B} & SFT + 30 Sim-RL & $\times$ & $\times$ & $\times$ & \checkmark & 88.8 & $6{,}150^{\dagger}$ \\
      \midrule
      \multicolumn{8}{@{}l}{\emph{Autoregressive Text-Action RUAs}} \\
      \quad \textsc{GPT-6 Astra} & Frontier API & \checkmark & $\times$ & $\times$ & \checkmark & 80.6 & $18{,}560$ \\
      \quad \textsc{PEAR-27B} & Online Sim-RL & \checkmark & $\times$ & $\times$ & \checkmark & 74.4 & $197{,}663$ \\
      \quad \textsc{EASG-0.8B} & Action-Space SFT & \checkmark & $\times$ & $\times$ & \checkmark & 83.3 & -- \\
      \midrule
      \textbf{\method{}-4B (Ours)} & Offline SFT Only & \checkmark & \checkmark & \checkmark & \checkmark & \textbf{95.4} & \textbf{\ruaAdaptChunkMean{}} \\
      \bottomrule
    \end{tabular*}%
    }
  \end{center}
  \vspace{-0.05in}
\end{table*}

We conduct extensive closed-loop manipulation and multimodal evaluations across single-arm, bimanual, and unseen tabletop environments to investigate the following questions:
\textbf{1)}~Can \method{} outperform prior tool-augmented and autoregressive text-action RUAs in closed-loop single-arm and bimanual manipulation?
\textbf{2)}~Does \method{} achieve real-time closed-loop inference latency compared to prior tool-augmented and autoregressive text-action RUAs?
\textbf{3)}~Does \method{} preserve open-ended multimodal reasoning and zero-shot tool use without action-token leakage?
\textbf{4)}~Can \method{} generalize zero-shot to unseen tabletop scenes requiring sensor tool queries, interactive responses, and real-time pick-and-place?
\textbf{5)}~What are the individual contributions of language-insulated trajectory decoding and first-token greedy routing?

\subsection{Experimental Setup}
\label{sec:exp_setup}

\textbf{Model Architecture and Timing Protocol.}
We instantiate \method{} on RoboBrain2.5-4B~\cite{ji2025robobrain} with the LM head $100\%$ frozen; training uses LoRA~\cite{hu2022lora} merged into the backbone weights before evaluation without test-time mode flags or adapter toggling. Each action chunk spans $T_w = 0.40$\,s ($H = 8$ steps at $20$\,Hz) using $K = 25$ parallel action queries per arm ($2K = 50$ bimanual) over $C = 256$ action sub-vocabulary tokens. Single-GPU ($\text{batch}=1$) latency is reported as \textbf{Chunk / Call Latency} (ms/chunk for continuous trajectory chunks vs.\ ms/call for discrete RUA invocations; zero-pause real-time threshold $<400$\,ms per $0.40$\,s chunk at $20$\,Hz).

\textbf{Post-Training Implementation Details.}
\method{} is trained via single-stage offline SFT ($20{,}000$ base steps plus $1{,}200$ subgoal-alignment steps) on robot trajectories ($83.5\%$), multimodal VQA ($11.5\%$), and general tool schemas ($5.0\%$). During training, multi-view deliberative turns apply a stochastic cross-modal anti-shortcut attention mask $B \sim \mathrm{Bernoulli}(\rho)$ alongside proprioceptive dropout to prevent causal confusion~\cite{dehaan2019causal}; at test time, the mask is removed ($B = 0$, $0$\,ms cost; formalization and mutual-information lower bound in \cref{app:antishortcut,app:exp_details}).

\textbf{Benchmarks and Baselines.}
We evaluate on:
(1) \emph{Closed-Loop Manipulation}: \textsc{LIBERO}~\cite{liu2023libero} ($2{,}000$ episodes across \emph{Spatial}, \emph{Object}, \emph{Goal}, and \emph{LIBERO-10}) and bimanual \textsc{RoboTwin 2.0}~\cite{chen2025robotwin2} ($2{,}000$ windows across $50$ tasks and $5$ dual-arm bodies plus $100$ anomaly trials);
(2) \emph{General Capabilities ($4{,}933$ items across $7$ benchmarks)}: \textsc{CV-Bench}~\cite{tong2024cambrian} ($2{,}638$), \textsc{RealWorldQA}~\cite{xai2024realworldqa} ($765$), \textsc{MMMU}~\cite{yue2024mmmu} ($900$), \textsc{ERQA}~\cite{gemini2025robotics} ($400$), \textsc{Where2Place}~\cite{yuan2024robopoint} ($100$), \textsc{Spatial-VQA} ($100$-item \textsc{SAT} split, \citealp{ray2024sat}), and \textsc{Tool-Eval-30} ($30$ queries across $16$ unseen tool schemas); and
(3) \emph{Unseen Tabletop Pick-and-Place}: zero-shot sorting and dialogue + pick-and-place under the standard $300$-step ($15$\,s at $20$\,Hz) horizon across $7$ unseen MuJoCo~\cite{todorov2012mujoco} scenes against \emph{Tool-Augmented RUAs} (\textsc{CaPtain}, \citealp{fan2026captain}; \textsc{Fast-RUA}, \citealp{guo2026fastrua}) and \emph{Autoregressive Text-Action RUAs} (\textsc{GPT-6 Astra}, \citealp{zhang2026gpt6astra}; \textsc{PEAR-27B}, \citealp{tang2026pear}; \textsc{EASG-0.8B}, \citealp{yi2026easg}).

\subsection{Main Results: Manipulation, Real-Time Latency, and General Capabilities}
\label{sec:main_results}

\begin{figure}[t]
  \centering
  \includegraphics[width=0.86\columnwidth]{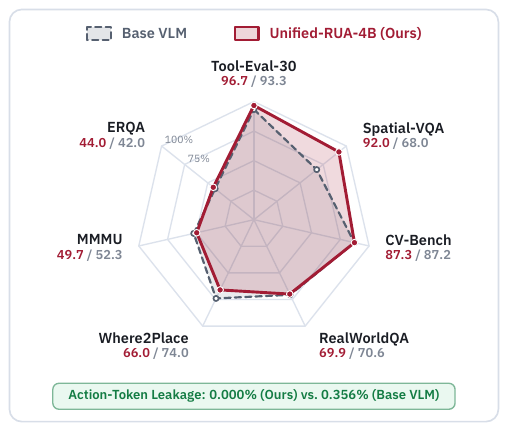}
  \vspace{-0.11in}
  \caption{\textbf{General capabilities across multimodal and unseen tool-use benchmarks.} \method{}-4B preserves the base VLM across general visual benchmarks while improving spatial reasoning and unseen tool calling with $0.000\%$ action-token leakage.}
  \label{fig:vlm_radar}
  \vspace{-0.04in}
\end{figure}

\textbf{\method{} Outperforms Prior RUAs in Closed-Loop Manipulation.}
In \cref{tab:main_results}, \method{}-4B uniquely satisfies all four unified RUA capabilities---raw-RGB perception, no external code/IK pipeline, native continuous chunking, and intact VLM/tool intelligence---reaching \textbf{\ruaLibAvg{}} across $2{,}000$ \textsc{LIBERO} episodes (\emph{Spatial} \ruaLibSpat{}, \emph{Object} \ruaLibObj{}, \emph{Goal} \ruaLibGoal{}, \emph{LIBERO-10} \ruaLibTen{}). From pure RGB and offline SFT alone, \method{}-4B surpasses tool-augmented RUAs (\textsc{CaPtain-4B} $73.8\%$; \textsc{Fast-RUA-27B} $88.8\%$ with $30$ online RL updates and RGB-D 3D tools, or $72.5\%$ for \textsc{Fast-RUA-4B} same-GPU) and autoregressive text-action RUAs (\textsc{GPT-6 Astra} $80.6\%$ at max effort~\cite{tang2026pear}, \textsc{PEAR-27B} $74.4\%$, \textsc{EASG-0.8B} $83.3\%$). Expanding to $2K{=}50$ parallel queries yields single-pass 14-DoF bimanual control with \textbf{\ruaTwinMae{}\,mm} TCP MAE ($1.80^\circ$ rotation MAE, $98.7\%$ gripper accuracy) and \textbf{\ruaTwinRollback{}} ($100/100$) stage-anomaly rollback across five dual-arm bodies in \textsc{RoboTwin 2.0}.

\textbf{\method{} Achieves Real-Time Closed-Loop Inference Latency.}
Under single-GPU ($\text{batch}=1$, NVIDIA RTX PRO~6000) closed-loop execution (\cref{tab:main_results}), \method{}-4B averages \textbf{\ruaAdaptChunkMean{}\,ms/chunk} across full episodes---accounting for all $\tokthink{}$ and subgoal tool updates---while the $88.3\%$ smooth cruising chunks execute at a median of just \textbf{$p_{50}{=}\ruaAdaptChunkPfi{}$\,ms/chunk} (\ruaDirectChunkMean{}\,ms mean, \ruaDirectChunkMs{}\,ms $p_{50}$ direct-only), around half of the $400$\,ms real-time budget per $0.40$\,s $20$\,Hz chunk. On the same single PRO~6000 (\texttt{TP=1} vLLM, no draft model), \method{}-4B outpaces tool-augmented RUAs---\textsc{Fast-RUA-4B} ($1{,}248.3$\,ms/call; $1{,}066.4$\,ms API + SAM-3), \textsc{CaPtain-4B} ($4{,}043.3$\,ms/call; $2{,}896.1$\,ms API + Molmo2-8B/sandbox), and \textsc{Fast-RUA-27B} ($6{,}150.2$\,ms/call; $5{,}535.0$\,ms API + SAM-3, or ${<}1{,}000$\,ms with 2-GPU \texttt{TP=2} + DFlash2)---and autoregressive text-action RUAs ($18{,}560\text{--}197{,}663.2$\,ms/call) by one to three orders of magnitude.

\textbf{\method{} Preserves General Multimodal and Zero-Shot Tool Capabilities.}
Across all $4{,}933$ items in the seven VLM and tool benchmarks (\cref{fig:vlm_radar}; full breakdown in \cref{app:exp_details}), complementary logit masking (\cref{prop:spectral}) reduces \emph{action-token leakage} to \emph{strictly zero} (\textbf{$0$ leaked tokens, \ruaLeakage{}}), compared to $0.356\%$ ($85 / 23{,}851$) incidental hits in the untouched base VLM and $97.0\%$ leakage under unmasked action-token fine-tuning. \method{}-4B attains \textbf{\ruaToolEval{}\%} ($29/30$) on unseen \textsc{Tool-Eval-30} (base $93.3\%$) and \textbf{\ruaSpatVqa{}\%} ($+24.0$\,pp) on \textsc{Spatial-VQA}, while preserving \textsc{CV-Bench} (\ruaCvBench{}\%), \textsc{RealWorldQA} (\ruaRwQa{}\%), \textsc{Where2Place} (\ruaWhereP{}\%), \textsc{MMMU} (\ruaMmmu{}\%), and \textsc{ERQA} (\ruaErqa{}\%), directly enabling unseen real-time tasks coupling tool/dialogue interaction with continuous control.

\subsection{Zero-Shot Tool- and Dialogue-Grounded Pick-and-Place}
\label{sec:zeroshot}

\begin{figure*}[t]
  \centering
  \includegraphics[width=\textwidth]{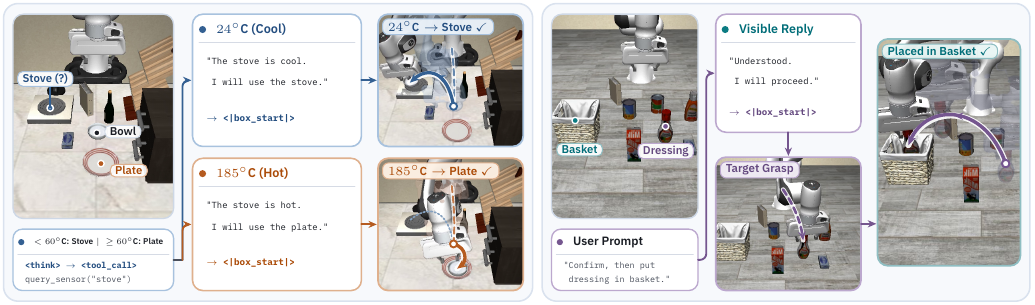}
  \vspace{-0.11in}
  \caption{\textbf{Zero-shot manipulation across unseen tabletop scenes.} \textbf{Left:} From identical initial RGB frames, \method{}-4B queries live sensors, emits zero-leakage replies, and routes in one KV stream to diverging trajectories. \textbf{Right:} On an unseen cluttered tabletop, \method{}-4B delivers a confirmation reply before grasping and placing the target into a basket.}
  \label{fig:zeroshot}
  \vspace{-0.04in}
\end{figure*}

\begin{table}[t]
  \caption{\textbf{Zero-shot evaluation across unseen tabletop environments} comparing paired RUAs under no-limit (pause-simulator) execution, the standard $300$-step ($15$\,s at $20$\,Hz) horizon, and median episode duration (per-scene breakdown in \cref{tab:zeroshot_per_scene}).}
  \label{tab:zeroshot}
  \begin{center}
    {\small
    \renewcommand{\arraystretch}{0.92}
    \setlength{\tabcolsep}{0pt}
    \begin{tabular*}{\columnwidth}{@{\extracolsep{\fill}}lccc@{}}
      \toprule
      \textbf{Robot-Use Agent} & \makecell{\textbf{No-Limit}\\\textbf{Success}} & \makecell{\textbf{$\le 15$\,s}\\\textbf{Success}} & \makecell{\textbf{Median}\\\textbf{Time $\downarrow$}} \\
      \midrule
      \multicolumn{4}{@{}l@{}}{\emph{Counterfactual Sensor-Tool Sorting ($2$ conditions, $20$ eps)}} \\
      \hspace{0.45em}\textsc{CaPtain-4B} & 70.0\% & 0.0\% & 105.5\,s \\
      \hspace{0.45em}\textsc{Fast-RUA-4B} & 0.0\% & 0.0\% & 17.9\,s \\
      \hspace{0.45em}\textsc{Fast-RUA-27B} & 0.0\% & 0.0\% & 78.3\,s \\
      \hspace{0.45em}\textsc{PEAR-27B} & 80.0\% & 0.0\% & 422.6\,s \\
      \hspace{0.45em}\textbf{\method{}-4B (Ours)} & \textbf{85.0\%} & \textbf{85.0\%} & \textbf{10.5\,s} \\
      \midrule
      \multicolumn{4}{@{}l@{}}{\emph{Unseen-Scene Dialogue + Pick-and-Place ($7$ scenes, $42$ eps)}} \\
      \hspace{0.45em}\textsc{CaPtain-4B} & 81.0\% & 0.0\% & 93.9\,s \\
      \hspace{0.45em}\textsc{Fast-RUA-4B} & 78.6\% & 23.8\% & 16.4\,s \\
      \hspace{0.45em}\textsc{Fast-RUA-27B} & \textbf{100.0\%} & 0.0\% & 44.4\,s \\
      \hspace{0.45em}\textsc{PEAR-27B} & 40.5\% & 0.0\% & 542.1\,s \\
      \hspace{0.45em}\textbf{\method{}-4B (Ours)} & 90.5\% & \textbf{85.7\%} & \textbf{10.2\,s} \\
      \bottomrule
    \end{tabular*}%
    }
  \end{center}
  \vspace{-0.14in}
\end{table}

\textbf{\method{} Generalizes Zero-Shot to Unseen Tabletop Pick-and-Place.}
We evaluate paired RUAs zero-shot across $62$ episodes in unseen MuJoCo tabletop environments (\cref{fig:zeroshot,tab:zeroshot}), counting both policy inference and tool wait on the $20$\,Hz physical clock against \textsc{LIBERO}'s standard $300$-step ($15.0$\,s) horizon. The benchmark comprises two suites (\cref{app:zeroshot_detail}): \emph{Counterfactual Sensor-Tool Sorting} ($20$ episodes, $2$ thermal conditions), requiring a live temperature query on identical initial RGB frames to place a bowl on the stove ($24^\circ\text{C}$) or plate ($185^\circ\text{C}$); and \emph{Unseen-Scene Dialogue + Pick-and-Place} ($42$ episodes across $7$ scenes covering novel textures, 3D cabinet elevation, distractor-cluttered mug and basket placement, and $+90^\circ$ rotated poses), requiring a visible confirmation reply before continuous execution. Both \textsc{Fast-RUA} scales fail autonomous sensor branching ($0.0\%$, $0/20$ calls vs.\ $100.0\%$ for \method{}-4B); on dialogue + pick-and-place, \textsc{Fast-RUA-4B} drops from $78.6\%$ to $23.8\%$ within $15$\,s ($p_{50}{=}16.4$\,s; McNemar $p{=}0.0072$), while \textsc{Fast-RUA-27B} reaches $100.0\%$ untimed via RGB-D depth (vs.\ $90.5\%$ pure-RGB for \method{}-4B, $p{=}0.125$) but $0.0\%$ within $15$\,s ($p_{50}{=}44.4$\,s). \textsc{CaPtain-4B} ($p_{50}{=}93.9\text{--}105.5$\,s) and \textsc{PEAR-27B} ($p_{50}{=}422.6\text{--}542.1$\,s) likewise score $0.0\%$ within $15$\,s ($p \le 1.5{\times}10^{-5}$). In contrast, \method{}-4B pairs zero-leakage replies ($0$ leaked tokens) with $20$\,Hz trajectories to achieve \textbf{$85.0\%$} ($p_{50}{=}10.5$\,s) and \textbf{$85.7\%$} ($p_{50}{=}10.2$\,s) within $15$\,s, with $+90^\circ$ rotated box grasps ($66.7\%$) marking the main geometric limit of pure 2D RGB (\cref{tab:zeroshot_per_scene}).

As visualized in \cref{fig:zeroshot}, both tasks execute inside a single continuous KV stream without external mode switches. From identical initial RGB observations (\cref{fig:zeroshot}, left), \method{}-4B emits $\tokthink{}$ to invoke \texttt{query\_sensor("stove")}, delivers a temperature-consistent natural-language reply, and immediately transitions via $\tokbox{}$ into diverging $20$\,Hz trajectories to the stove ($24^\circ\text{C}$) or plate ($185^\circ\text{C}$). On unseen cluttered tabletops (\cref{fig:zeroshot}, right), \method{}-4B outputs a zero-leakage confirmation reply before seamlessly grasping the salad dressing bottle and clearing five surrounding distractors into the woven basket.

\subsection{Ablation Studies}
\label{sec:ablations}

\begin{table}[t]
  \captionsetup{singlelinecheck=false}
  \caption{\textbf{Unified Output Interface ablation.} We compare decoding interfaces (top, PRO~6000) and trajectory bases (bottom).}
  \label{tab:ablation_interface}
  \begin{center}
    {\small
    \setlength{\tabcolsep}{0pt}
    \begin{tabular*}{\columnwidth}{@{\extracolsep{\fill}}lcc@{}}
      \toprule
      \textbf{Output Interface} & \makecell{\textbf{Decoding}\\\textbf{($p_{50}$ Latency)}} & \makecell{\textbf{VQA \& Tools}\\\textbf{(Drift / Leak.)}} \\
      \midrule
      \hspace{0.3em}AR Tokens & $8$ steps ($252.7$\,ms) & Degraded \\
      \hspace{0.3em}w/ External MLP Head & $1$ Pass ($66.7$\,ms) & $0.0\%$ ($\mathcal{R}_\perp{=}0.79$) \\
      \hspace{0.3em}\textbf{Insulated Sub-Vocab} & \textbf{1 Pass} ($72.6$\,ms) & \textbf{96.7\%} ($0\%$ Leak.) \\
      \midrule
      \textbf{Trajectory Basis} & \makecell{\textbf{Start Error}\\\textbf{(mm) $\downarrow$}} & \makecell{\textbf{All-Step MAE}\\\textbf{(mm) $\downarrow$}} \\
      \midrule
      \hspace{0.3em}Periodic \textsc{DCT-II} & 0.90 & 0.96 \\
      \hspace{0.3em}\textbf{Legendre (Ours)} & \textbf{0.43} ($-52.2\%$) & \textbf{0.71} ($-26.0\%$) \\
      \bottomrule
    \end{tabular*}%
    }
  \end{center}
\end{table}

\textbf{Both Language-Insulated Trajectory Decoding and First-Token Routing Are Essential.}
With $M=4$ Legendre polynomials per coordinate (\cref{tab:ablation_interface}, bottom), chunk-start error falls from $0.90$ to $0.43$\,mm (\textbf{$52.2\%$}) and all-step MAE from $0.96$ to $0.71$\,mm relative to periodic \textsc{DCT-II}~\cite{pertsch2025fast}.

In \cref{tab:ablation_interface} (top), autoregressive decoding takes eight steps ($252.7$\,ms) and distorts language logits. An external MLP head takes one pass ($66.7$\,ms), but VQA and tool accuracy fall to $0.0\%$. We measure the fraction of the gradient norm outside the action subspace $\mathcal T_{\Anchors}$ (\cref{prop:spectral}) as
\[
  \mathcal R_\perp \coloneqq
  \frac{\|(I-P_{\mathcal T_{\Anchors}})\nabla_{h_k}\mathcal L_{\mathrm{act}}\|_2}
       {\|\nabla_{h_k}\mathcal L_{\mathrm{act}}\|_2}.
\]
The external head yields $\mathcal R_\perp=0.791$ ($79.1\%$) versus $5.4{\times}10^{-7}$ for our insulated sub-vocabulary. Only our decoder combines single-pass control ($72.6$\,ms), $96.7\%$ unseen tool accuracy, and $0.000\%$ action-token leakage.

In \cref{tab:ablation_routing}, across $40{,}854$ \textsc{LIBERO} chunks at $\mathrm{temp}{=}0$, first-token greedy routing produces \textbf{zero} empty $\tokthink\tokethink$ blocks ($88.3\%$ direct, $11.7\%$ deliberative, $5.17$ text tokens/chunk), confirming \cref{prop:dilution}. When stale subgoal states are injected mid-episode ($40$ trials), visual conflict triggers $\tokthink{}$ and \texttt{todo\_patch(reopen)} on $40/40$ episodes ($0/40$ false triggers) for \textbf{\ruaSelfCorr{}} ($38/40$) self-correction at \ruaAdaptChunkMean{}\,ms/chunk mean. Removing $\tokthink{}$ routing drops self-correction to $0.0\%$ and reduces sensor sorting (\cref{tab:zeroshot}) to $50.0\%$ blind guessing ($0/20$ calls). Finally, training-only anti-shortcut masking enables $10/10$ counterfactual $\tokthink{}$ trajectory reversals ($7.69$\,mm shift) at $0$\,ms inference cost (\cref{app:antishortcut}).

\begin{table}[t]
  \captionsetup{singlelinecheck=false}
  \caption{\textbf{Unified Generation Stream ablation} across $40{,}854$ \textsc{LIBERO} chunks and $40$ stale-state anomaly episodes.}
  \label{tab:ablation_routing}
  \begin{center}
    {\small
    \setlength{\tabcolsep}{2.5pt}
    \begin{tabular*}{\columnwidth}{@{\extracolsep{\fill}}lcc@{}}
      \toprule
      \textbf{Evaluation Metric} & \makecell{\textbf{w/o $\tokthink{}$}\\\textbf{Routing}} & \makecell{\textbf{First-Token}\\\textbf{Routing (Ours)}} \\
      \midrule
      Direct / Think Ratio & $100.0\% / 0.0\%$ & $88.3\% / 11.7\%$ \\
      Chunk Mean (ms) $\downarrow$ & \textbf{\ruaDirectChunkMean{}} & \ruaAdaptChunkMean{} \\
      \textsc{LIBERO} (\%) $\uparrow$ & 94.8 & \textbf{95.4} \\
      Self-Correction $\uparrow$ & $0.0\%$ ($0/40$) & \textbf{\ruaSelfCorr{} ($38/40$)} \\
      \bottomrule
    \end{tabular*}%
    }
  \end{center}
\end{table}

\section{Conclusion}
\label{sec:conclusion}

We presented \method{}, advancing Robot-Use Agents beyond external 3D/code pipelines and autoregressive text-action bottlenecks into a self-contained generalist controller. Uniting a \emph{unified output interface}---single-pass Legendre trajectory decoding inside an insulated frozen LM head---with a \emph{unified generation stream}---deterministic first-token routing between zero-text $20$\,Hz servoing and prefix-KV subgoal reasoning---\method{} reconciles real-time single-arm and bimanual manipulation, online self-correction, and intact VLM/tool intelligence within one 4B model.\label{end_of_main_body}

\clearpage
\section*{AI Use Statement}
Large language models were used to assist with literature organization, \LaTeX{} typesetting, grammatical polishing, and code refactoring during experimental development. All theoretical formulations, mathematical proofs, experimental designs, empirical validations, and scientific claims were verified and are the full responsibility of the authors.

\section*{Impact Statement}
This paper studies machine learning methods that unify multimodal reasoning, general tool invocation, and native continuous robotic trajectory generation within a single pretrained vision-language model without external action heads or external 3D perception and inverse-kinematics pipelines. Preserving natural language, visual question answering, and explicit subgoal reasoning alongside closed-loop physical control can improve transparency, human-in-the-loop auditability, and online self-correction when deploying robot-use agents in physical environments. Physical deployment of autonomous manipulation policies remains subject to standard hardware safety limits and human oversight; beyond established considerations in robotic learning, we identify no specific adverse societal impacts requiring special mitigation.

\bibliography{references}
\bibliographystyle{icml2027}

\newpage
\appendix
\crefalias{section}{appendix}
\crefalias{subsection}{appendix}
\onecolumn
\section{Theoretical Proofs and Training-Only Anti-Shortcut Regularization}
\label{app:proofs}

In this appendix, we provide complete proofs for \cref{prop:spectral,prop:dilution} alongside the formalization, architectural schematic, and conditional mutual-information lower bound for training-only cross-modal anti-shortcut attention masking (\cref{app:antishortcut}).

\subsection{Proof of \texorpdfstring{\cref{prop:spectral}}{Proposition 3.1} (Language Insulation and Zero-Bias Parallel Trajectory Decoding)}

\begin{proof}
\textbf{Part 1 (Language Insulation and Subspace Gradient Containment).}
Let $z_v = \inner{w_v}{h_k}$ ($v \in \Vocab$) denote the full pre-softmax logits at parallel action query slot $k$ computed against the frozen LM head vectors $\{w_v\}_{v \in \Vocab}$. Under the logit-masked action distribution $q_\theta(\cdot \mid h_k)$ in \cref{eq:subspace_softmax}, $q_\theta$ depends solely on $\{z_a : a \in \Anchors\}$ and is invariant to $\{z_v : v \in \LangVocab\}$ where $\LangVocab = \Vocab \setminus \Anchors$. By the chain rule, for any differentiable action objective $\mathcal{L}_{\mathrm{act}}(q_\theta(\cdot \mid h_k))$,
\begin{equation}
  \frac{\partial \mathcal{L}_{\mathrm{act}}}{\partial z_v} = 0 \quad \forall v \in \LangVocab.
\end{equation}
By contrast, an unmasked full-vocabulary action cross-entropy loss $-\log \frac{\exp(z_{a^\star})}{\sum_{v \in \Vocab}\exp(z_v)}$ produces $\frac{\partial \mathcal{L}_{\mathrm{full}}}{\partial z_v} = p(v \mid h_k) > 0$ for every $v \in \LangVocab$, pushing $h_k$ away from all natural-language and tool-calling token directions at every step.

Next, define $\eta_j \coloneqq \frac{\partial \mathcal{L}_{\mathrm{act}}}{\partial z_{a_j}}$ for $j \in \{1,\dots,C\}$. Because $q_\theta(j \mid h_k) = \frac{\exp(z_{a_j})}{\sum_{\ell=1}^C \exp(z_{a_\ell})}$ is invariant to uniform shifts $(z_{a_1},\dots,z_{a_C}) \mapsto (z_{a_1} + \gamma,\dots,z_{a_C} + \gamma)$ for any $\gamma \in \R$, differentiating $\mathcal{L}_{\mathrm{act}}(q_\theta(z_{\Anchors} + \gamma\mathbf{1}_C))$ at $\gamma=0$ yields $\sum_{j=1}^C \eta_j = 0$, so $\eta_1 = -\sum_{j=2}^C \eta_j$. Because the LM head vectors $\{w_v\}_{v \in \Vocab}$ are frozen, backpropagation into $h_k$ gives
\begin{equation}
  \nabla_{h_k} \mathcal{L}_{\mathrm{act}}
  = \sum_{j=1}^{C} \eta_j w_{a_j}
  = \eta_1 w_{a_1} + \sum_{j=2}^{C} \eta_j w_{a_j}
  = \sum_{j=2}^{C} \eta_j (w_{a_j} - w_{a_1}) \in \mathcal{T}_{\Anchors},
\end{equation}
where $\mathcal{T}_{\Anchors} = \spanop\{w_{a_j} - w_{a_1}\}_{j=2}^C$ has dimension at most $C - 1 \ll d_{\mathrm{model}}$. For any relative natural-language log-odds direction $u = w_v - w_{v'}$ ($v, v' \in \LangVocab$) satisfying $\norm{P_{\mathcal{T}_{\Anchors}} u}_2 \le \varepsilon \norm{u}_2$ and any direct representation update $\delta \in \mathcal{T}_{\Anchors}$ at $h_k$ (e.g., under an isotropic feature kernel; empirically $\mathcal{R}_\perp = 5.4{\times}10^{-7}$ across the adapted backbone), Cauchy--Schwarz yields
\begin{equation}
  \abs{\inner{w_v - w_{v'}}{\delta}} = \abs{\inner{u}{P_{\mathcal{T}_{\Anchors}} \delta}} = \abs{\inner{P_{\mathcal{T}_{\Anchors}} u}{\delta}} \le \varepsilon \norm{u}_2 \norm{\delta}_2,
\end{equation}
bounding first-order relative language log-odds perturbations by $\mathcal{O}(\varepsilon)$.

\textbf{Part 2 (Boundary-Free Legendre Decay and Zero Interior Quantization Bias).}
Because the Sturm--Liouville coefficient $(1-\tau^2)$ of the Legendre operator vanishes at $\tau = \pm 1$ under uniform $L^2([-1,1])$ weight $w(\tau) \equiv 1$, orthogonal projection $\Pi_M$ onto $\{\tilde{P}_m\}_{m=0}^{M-1}$ imposes no periodic boundary constraints~\citep[Section~5.4.2]{canuto2006spectral}. Consequently, any smooth non-periodic trajectory $\xi_d^\star \in H^r([-1,1])$ ($r \ge 1$) satisfies $\|\xi_d^\star - \Pi_M \xi_d^\star\|_{L^2([-1,1])} \le C_r M^{-r} \|\xi_d^{\star(r)}\|_{L^2([-1,1])}$. Conversely, expanding a non-periodic reaching motion with nonzero endpoint velocity $\xi_d^{\star\prime}(\pm 1) \neq 0$ in a cosine series (the continuous counterpart of DCT-II) introduces slope discontinuities of size $2\abs{\xi_d^{\star\prime}(\pm 1)}$ in the even-periodic extension, limiting spectral coefficient decay to $\mathcal{O}(m^{-2})$ and $L^2$ convergence to $\mathcal{O}(M^{-3/2})$ (with $\mathcal{O}(M^{-1})$ pointwise boundary error; cf.~\citealp{trefethen2019approximation}).

Finally, for any continuous target coefficient $c_k^\star \in [b_1, b_C]$ ($1 \le k \le 6M$), pick an adjacent bin pair $b_j \le c_k^\star \le b_{j+1}$ and set $\lambda = (b_{j+1} - c_k^\star)/(b_{j+1} - b_j) \in [0, 1]$. The two-hot distribution $q^\star \in \Simplex^{C-1}$ with $q^\star_j = \lambda$, $q^\star_{j+1} = 1 - \lambda$, and $q^\star_\ell = 0$ otherwise satisfies $\sum_{\ell=1}^C q^\star_\ell b_\ell = c_k^\star$. Because $\{w_{a_\ell}\}_{\ell=1}^C$ has full rank $C \le d_{\mathrm{model}}$, the linear map $h_k \mapsto (\inner{w_{a_1}}{h_k},\dots,\inner{w_{a_C}}{h_k})^\top$ is surjective onto $\R^C$, allowing $q_\theta(\cdot \mid h_k)$ to approximate $q^\star$ arbitrarily closely and achieving $\inf_{h_k \in \R^{d_{\mathrm{model}}}} \big|\sum_{\ell=1}^C q_\theta(\ell \mid h_k) b_\ell - c_k^\star\big| = 0$. Evaluating all $K$ deterministic query positions simultaneously requires $\mathcal{O}(1)$ forward passes.
\end{proof}

\subsection{Proof of \texorpdfstring{\cref{prop:dilution}}{Proposition 3.2} (Empty-Think Probability Dilution vs.\ First-Token Greedy Routing)}

\begin{proof}
\textbf{Part 1 (Empty-Think Probability Dilution).}
Under the empty-think prefix parameterization, every assistant response begins deterministically with $y_1 = \tokthink{}$. Conditioned on $y_1 = \tokthink{}$ and multimodal context $x$, the next-token distribution over $y_2 \in \LangVocab$ splits into:
\begin{itemize}[leftmargin=1.5em,itemsep=1pt,topsep=2pt]
  \item \emph{Direct trajectory execution} ($y_2 = \tokethink{}$), carrying total probability mass $\Prob(y_2 = \tokethink{} \mid y_1 = \tokthink{}, x) = 1 - \alpha(x)$;
  \item \emph{Non-empty deliberation} ($y_2 = w \in \Vocab_{\mathrm{init}}$), where $\tokethink{} \notin \Vocab_{\mathrm{init}}$ and $\sum_{w \in \Vocab_{\mathrm{init}}} \pi(w \mid x) = 1$, assigning individual opening-word probability $\Prob(y_2 = w \mid y_1 = \tokthink{}, x) = \alpha(x)\,\pi(w \mid x)$.
\end{itemize}
Deterministic greedy ($\argmax$) decoding at $y_2$ selects $\tokethink{}$ whenever its singleton mass exceeds the largest individual opening-word mass:
\begin{equation}
  1 - \alpha(x) > \max_{w \in \Vocab_{\mathrm{init}}} \alpha(x)\,\pi(w \mid x) = \frac{\alpha(x)}{N_{\mathrm{eff}}(x)},
\end{equation}
where $N_{\mathrm{eff}}(x) = (\max_{w \in \Vocab_{\mathrm{init}}} \pi(w \mid x))^{-1} \ge 1$. Rearranging directly gives
\begin{equation}
  \alpha(x) < \frac{N_{\mathrm{eff}}(x)}{N_{\mathrm{eff}}(x) + 1} = \alpha_{\mathrm{empty}}^*(x),
\end{equation}
proving \cref{eq:dilution_threshold}. Whenever opening reasoning phrases exhibit natural lexical diversity $N_{\mathrm{eff}}(x) \gg 1$, greedy decoding suppresses deliberation across the entire interval $\alpha(x) \in (1/2, \alpha_{\mathrm{empty}}^*(x))$.

\textbf{Part 2 (First-Token Greedy Routing).}
Under first-token greedy routing, $y_1$ is decoded immediately after the assistant header with empty thinking blocks excluded from the training support, i.e., $\Prob(y_2 = \tokethink{} \mid y_1 = \tokthink{}, x) = 0$. Direct control turns assign $y_1 = \tokbox{}$ with probability $\Prob(y_1 = \tokbox{} \mid x) = 1 - \alpha(x)$, whereas deliberative and tool turns assign $y_1 = \tokthink{}$ with marginalized probability $\Prob(y_1 = \tokthink{} \mid x) = \sum_{w \in \Vocab_{\mathrm{init}}} \Prob(y_1 = \tokthink{}, y_2 = w \mid x) = \alpha(x)$. Consequently, greedy $\argmax_{v \in \LangVocab} \Prob(y_1 = v \mid x)$ selects $\tokthink{}$ if and only if $\alpha(x) > 1 - \alpha(x) \iff \alpha(x) > 1/2$ (up to measure-zero ties), recovering Bayes-optimal 0--1 mode switching independently of $N_{\mathrm{eff}}(x)$ while saving two redundant boundary tokens on every direct trajectory chunk.
\end{proof}

\subsection{Training-Only Cross-Modal Anti-Shortcut Attention Masking}
\label{app:antishortcut}

\begin{figure}[!ht]
  \centering
  \includegraphics[width=0.68\textwidth]{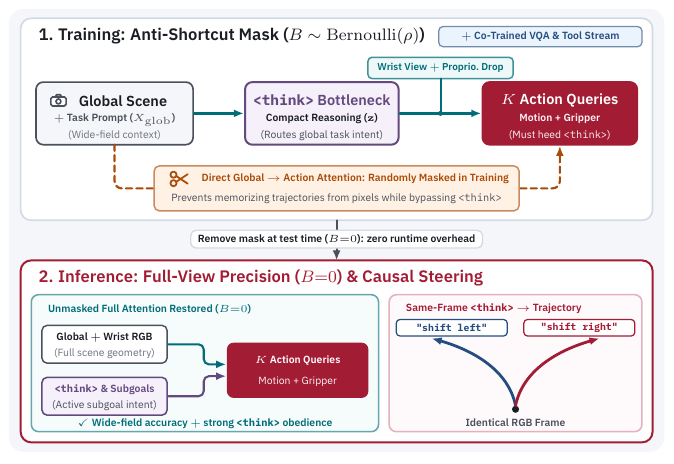}
  \vspace{-0.10in}
  \caption{\textbf{Training-only anti-shortcut attention masking.}
  \textbf{(1)} Stochastic masking ($B \sim \mathrm{Bernoulli}(\rho)$) routes global task intent through the $\tokthink{}$ bottleneck during co-training;
  \textbf{(2)} removing the mask at inference ($B{=}0$) restores full-view precision and causal steering at zero runtime cost.}
  \label{fig:training}
\end{figure}

\textbf{Preventing Cross-Modal Visual Shortcuts Around Compact Reasoning.}
Because \cref{prop:spectral} insulates $\LangVocab$ from action-logit suppression, co-training robot demonstrations alongside multimodal VQA and general tool-calling corpora preserves pretrained language and tool priors in a single offline stage. However, placing compact $\tokthink{}$ reasoning tokens $\mathbf{z}$ and $K$ parallel action queries in the same causal attention sequence introduces a cross-modal shortcut~\cite{dehaan2019causal}: when global third-person views and task prompts $X_{\mathrm{glob}}$ correlate strongly with demonstration trajectories, the $K$ parallel action queries attend directly to $X_{\mathrm{glob}}$ and ignore $\mathbf{z}$, undermining mid-episode online self-correction when subgoal state $\mathcal{M}_t$ changes. Conversely, permanently blocking $X_{\mathrm{glob}}$ from action queries at test time would deprive trajectories of wide-field scene geometry when targets lie outside narrow wrist-camera views.

On multi-view deliberative training turns (\cref{fig:training}), we sample $B\sim\mathrm{Bernoulli}(\rho)$ with $\rho=0.5$. When $B=1$, we block direct attention from action queries to $X_{\mathrm{glob}}$ at every layer and apply dropout to $s_t$. The available local inputs $X_{\mathrm{loc}}$ comprise wrist images and any proprioception retained after dropout. Each arm uses its own wrist view for contact geometry. At inference, we remove the mask ($B=0$), restoring full scene access at \emph{zero runtime cost}.

\begin{proposition}[Causal Reasoning-to-Trajectory Lower Bound]
\label{prop:causal}
Let $P$ denote the joint distribution of global scene/prompt context $X_{\mathrm{glob}}$, available local inputs $X_{\mathrm{loc}}$, compact reasoning $\mathbf{z}$, and target trajectory bin assignments $\mathbf{a}$ with local residual uncertainty $H_P(\mathbf{a} \mid X_{\mathrm{loc}}) > 0$. Under anti-shortcut mask $B = 1$, direct attention paths from $X_{\mathrm{glob}}$ to the $K$ action queries are blocked across all layers so $p_\theta(\mathbf{a} \mid X_{\mathrm{glob}}, X_{\mathrm{loc}}, \mathbf{z}, B = 1) = p_\theta(\mathbf{a} \mid \mathbf{z}, X_{\mathrm{loc}}, B = 1)$. Then any $\mathbf{z}$-ignoring shortcut policy $q(\mathbf{a} \mid X_{\mathrm{loc}})$ incurs masked cross-entropy $\E_P[-\log q(\mathbf{a} \mid X_{\mathrm{loc}})] \ge H_P(\mathbf{a} \mid X_{\mathrm{loc}})$, and any policy $p_\theta$ achieving $\mathcal{L}_{\mathrm{mask}}(\theta) \coloneqq \E_P[-\log p_\theta(\mathbf{a} \mid \mathbf{z}, X_{\mathrm{loc}}, B = 1)] \le \epsilon$ satisfies
\begin{equation}
  \inf_{q(\cdot \mid X_{\mathrm{loc}})} \E_P\!\left[\log \frac{p_\theta(\mathbf{a} \mid \mathbf{z}, X_{\mathrm{loc}}, B = 1)}{q(\mathbf{a} \mid X_{\mathrm{loc}})}\right] \ge H_P(\mathbf{a} \mid X_{\mathrm{loc}}) - \epsilon,
  \qquad
  I_P(\mathbf{a}; \mathbf{z} \mid X_{\mathrm{loc}}) \ge H_P(\mathbf{a} \mid X_{\mathrm{loc}}) - \epsilon.
  \label{eq:cmi_bound}
\end{equation}
\end{proposition}

\begin{proof}
For any $\mathbf{z}$-ignoring distribution $q(\mathbf{a} \mid X_{\mathrm{loc}})$, non-negativity of $\KL$ gives $\E_P[-\log q(\mathbf{a} \mid X_{\mathrm{loc}})] = H_P(\mathbf{a} \mid X_{\mathrm{loc}}) + \E_{P(X_{\mathrm{loc}})}[\KL(P(\mathbf{a} \mid X_{\mathrm{loc}}) \,\|\, q(\mathbf{a} \mid X_{\mathrm{loc}}))] \ge H_P(\mathbf{a} \mid X_{\mathrm{loc}})$, so subtracting $\mathcal{L}_{\mathrm{mask}}(\theta) \le \epsilon$ immediately yields the first inequality in \cref{eq:cmi_bound}: whenever $\epsilon < H_P(\mathbf{a} \mid X_{\mathrm{loc}})$, $p_\theta(\cdot \mid \mathbf{z}, X_{\mathrm{loc}}, B = 1)$ cannot collapse to any $\mathbf{z}$-independent function of $X_{\mathrm{loc}}$. Likewise, decomposing
\begin{equation}
  \mathcal{L}_{\mathrm{mask}}(\theta)
  = H_P(\mathbf{a} \mid \mathbf{z}, X_{\mathrm{loc}}) + \E_{P(\mathbf{z}, X_{\mathrm{loc}})}\!\big[\KL\big(P(\mathbf{a} \mid \mathbf{z}, X_{\mathrm{loc}}) \,\|\, p_\theta(\mathbf{a} \mid \mathbf{z}, X_{\mathrm{loc}}, B = 1)\big)\big]
  \ge H_P(\mathbf{a} \mid \mathbf{z}, X_{\mathrm{loc}})
\end{equation}
and substituting $I_P(\mathbf{a}; \mathbf{z} \mid X_{\mathrm{loc}}) = H_P(\mathbf{a} \mid X_{\mathrm{loc}}) - H_P(\mathbf{a} \mid \mathbf{z}, X_{\mathrm{loc}}) \ge H_P(\mathbf{a} \mid X_{\mathrm{loc}}) - \mathcal{L}_{\mathrm{mask}}(\theta) \ge H_P(\mathbf{a} \mid X_{\mathrm{loc}}) - \epsilon$ establishes the second inequality in \cref{eq:cmi_bound}, forcing the $K$ parallel action queries to extract at least $H_P(\mathbf{a} \mid X_{\mathrm{loc}}) - \epsilon$ nats of task intent through $\mathbf{z}$.
\end{proof}

Empirically, on identical held-out RGB frames (\cref{fig:training}, bottom right), editing only the directional phrase inside $\tokthink{}$ (``shift left'' vs.\ ``shift right'') reverses the decoded continuous trajectory in \textbf{$10/10$} counterfactual pairs under both masked evaluation ($B = 1$, $23.06$\,mm median endpoint shift) and unmasked test-time execution ($B = 0$, $7.69$\,mm median endpoint shift at $0$\,ms runtime cost).

\section{Offline Data Synthesis, Post-Training Mixture, and Evaluation Details}
\label{app:exp_details}

\textbf{Cross-Frequency Local-TCP Trajectory Normalization.}
To accommodate control rates of $3\text{--}50$\,Hz and both operational-space deltas and end-effector target poses, we express each $T_w=0.40$\,s window in the chunk-initial local tool-center-point (TCP) frame. We project each coordinate of the relative 6-DoF trajectory $\xi^\star(\tau) \in \R^3 \times \sothree$ ($\tau\in[-1,1]$) onto $M=4$ orthonormal Legendre polynomials. We normalize the physical coefficients $c_{d,m}^\star$ to $c_k^\star$ using $6M=24$ fixed scales shared across arms and embodiments. Decoding reverses this normalization without embodiment-specific heads. For \textsc{RoboTwin 2.0}~\cite{chen2025robotwin2} and \textsc{RoboDojo}~\cite{chen2026robodojo}, $2K=50$ queries decode both arms in one pass. Under $B=1$, each query block receives its own arm's wrist-camera tokens.

\textbf{Zero-Rollout Offline Synthesis of Unified-Stream Supervision.}
Standard offline manipulation datasets provide raw visual-trajectory demonstrations paired with a single task instruction, lacking deliberation boundaries, recovery episodes, or tool- and dialogue-conditioned transitions. Without running online simulator rollouts, we synthesize unified-stream training sequences directly from offline trajectories through three data construction principles:
\begin{itemize}[leftmargin=1.4em,itemsep=1.5pt,topsep=2pt]
  \item \emph{Kinematics-grounded phase segmentation and routing:} We detect physical phase boundaries directly from demonstration kinematics---sustained gripper transitions, object lifts, and bimanual handovers---to partition each episode into ordered subgoals. Smooth interior frames are supervised with first-token $\tokbox{}$ for zero-text trajectory generation. Episode-initial and phase-boundary frames instead pair $\tokthink{}$, subgoal tool updates ($\toktcall{} \to \toktresp{}$), and the aligned $\tokbox{}$ trajectory with offline VLM observations, discarding any candidate text that contradicts measured end-effector motion.
  \item \emph{Counterfactual stale-state injection for self-correction:} Because successful demonstrations never exhibit state tracking errors, we sample pre-completion visual frames (e.g., open-gripper approach frames prior to grasp) and pair them with an artificially stale input subgoal state $\mathcal{M}_t$ that falsely marks the active step as completed. The target sequence supervises visual-conflict detection via $\tokthink{}$ and \texttt{todo\_patch(reopen)}, followed immediately in the same context by $\tokbox{}$ and the frame's ground-truth trajectory.
  \item \emph{Paired tool-branching and dialogue-to-trajectory recombination:} To synthesize interactive handoffs without simulator rollouts, we prepend short confirmation or target-query turns that transition directly from a natural-language reply into $\tokbox{}$ trajectory targets. For tool-conditioned branching, we pair demonstrations that manipulate the same object toward distinct destinations under a conditional rule and inject corresponding synthetic sensor returns ($\toktresp{}$) before the destination-matched reply and $\tokbox{}$ trajectory. Any incidental occurrences of reserved action tokens $\Anchors$ in synthesized text targets are losslessly re-encoded into byte-equivalent BPE subwords in $\LangVocab$.
\end{itemize}

\textbf{Optimization, Multimodal Co-Training Mixture, and Proprioceptive Dropout.}
Training runs on $4 \times \text{NVIDIA B200}$ GPUs in bfloat16 (global batch size $168$) under unit-weighted $\mathcal{L} = \mathcal{L}_{\mathrm{text}} + \mathcal{L}_{\mathrm{act}}$ using AdamW ($\beta_1=0.9, \beta_2=0.95$, weight decay $0.01$). Base co-training executes $20{,}000$ steps (${\sim}11.4$ wall-clock hours) under a cosine learning-rate schedule peaking at $1.5{\times}10^{-4}$ for language/merger LoRA ($r{=}32$) and $4.5{\times}10^{-5}$ for vision LoRA ($r{=}16$), followed by $1{,}200$ low-rate subgoal-alignment steps ($0.73$ hours; $3{\times}10^{-5} \to 3{\times}10^{-6}$) on mid-episode stale-subgoal recovery windows, after which all LoRA adapters are merged losslessly into the backbone for zero-overhead inference. The co-training mixture combines \textsc{LIBERO}~\cite{liu2023libero}, \textsc{RoboDojo}~\cite{chen2026robodojo}, \textsc{RoboTwin 2.0}~\cite{chen2025robotwin2} (clean and domain-randomized), six real-robot \textsc{OXE} datasets (\emph{Bridge V2}, \emph{Fractal}, \emph{Stanford Hydra}, \emph{Austin Sailor}, \emph{Berkeley UR5}, and \emph{TACO Play})~\cite{o2024open,walke2023bridgedata}, spatial VQA (\textsc{SAT}, \citealp{ray2024sat}; \textsc{VSR}, \citealp{liu2023vsr}), general VQA (\textsc{The Cauldron}, \citealp{laurencon2024cauldron}), and $28$ multi-candidate function-calling schemas ($75/25$ call-to-abstention split, strictly disjoint from the $16$ unseen schemas in \textsc{Tool-Eval-30}). Robot turns apply proprioceptive dropout ($50\%$ robot-pose masking and $15\%$ gripper/velocity masking) during training to regularize against proprioceptive overfitting. \cref{tab:vlm_full} reports the complete per-benchmark accuracy and action-token leakage comparison across all $4{,}933$ general-capability items plotted in \cref{fig:vlm_radar}.

\begin{table}[!ht]
  \captionsetup{singlelinecheck=false}
  \caption{\textbf{Per-benchmark general capability and action-token leakage comparison} across all $4{,}933$ items in \cref{fig:vlm_radar} between untouched RoboBrain2.5-4B (Base VLM) and \method{}-4B.}
  \label{tab:vlm_full}
  \begin{center}
    {\small
    \setlength{\tabcolsep}{0pt}
    \begin{tabular*}{\textwidth}{@{\extracolsep{\fill}}lrcccc@{}}
      \toprule
      \textbf{Benchmark} & \textbf{Items} & \makecell{\textbf{Base VLM}\\\textbf{Score (\%)}} & \makecell{\textbf{\method{}-4B}\\\textbf{Score (\%)}} & \makecell{\textbf{Base VLM}\\\textbf{Action Leakage}} & \makecell{\textbf{\method{}-4B}\\\textbf{Action Leakage}} \\
      \midrule
      \textsc{CV-Bench} & $2{,}638$ & 87.2 & \textbf{87.3} & $0.168\%$ ($20/11{,}899$) & \textbf{0.000\%} ($0$ tokens) \\
      \textsc{MMMU} (Validation) & $900$ & \textbf{52.3} & 49.7 & $0.432\%$ ($19/4{,}399$) & \textbf{0.000\%} ($0$ tokens) \\
      \textsc{RealWorldQA} & $765$ & \textbf{70.6} & 69.9 & $0.909\%$ ($14/1{,}541$) & \textbf{0.000\%} ($0$ tokens) \\
      \textsc{ERQA} & $400$ & 42.0 & \textbf{44.0} & $0.000\%$ ($0/800$) & \textbf{0.000\%} ($0$ tokens) \\
      \textsc{Where2Place} & $100$ & \textbf{74.0} & 66.0 & $0.000\%$ ($0/1{,}100$) & \textbf{0.000\%} ($0$ tokens) \\
      \textsc{Spatial-VQA} (\textsc{SAT}) & $100$ & 68.0 & \textbf{92.0} & $0.980\%$ ($30/3{,}060$) & \textbf{0.000\%} ($0$ tokens) \\
      \textsc{Tool-Eval-30} ($16$ unseen schemas) & $30$ & 93.3 & \textbf{96.7} & $0.190\%$ ($2/1{,}052$) & \textbf{0.000\%} ($0$ tokens) \\
      \midrule
      \textbf{Macro Average / Total Leakage} & \textbf{4,933} & 69.6 & \textbf{72.2} & $0.356\%$ ($85/23{,}851$) & \textbf{0.000\% ($0$ tokens)} \\
      \bottomrule
    \end{tabular*}%
    }
  \end{center}
  \vspace{-0.08in}
\end{table}

\textbf{Paired RUA Hardware Reproduction Protocol.}
For fair same-hardware comparisons across open-weight RUAs, \method{}-4B, official \textsc{Fast-RUA-4B} and \textsc{Fast-RUA-27B} (each co-located with the official SAM-3 RGB-D 3D segmentation service under standard single-GPU \texttt{TP=1} vLLM without auxiliary draft models), \textsc{CaPtain-4B} (with its official Molmo2-8B pointing service and persistent Python skill sandbox), and \textsc{PEAR-27B} were evaluated on a single NVIDIA RTX PRO~6000 GPU ($85.6$\,GiB, $\text{batch}=1$) across $40$ paired \textsc{LIBERO} episodes (first canonical seed per task) and all $62$ unseen tabletop episodes (\cref{tab:zeroshot}). For each episode, we record CUDA-synchronized policy API latency, external service and sandbox wait time (segmentation, pointing, and code execution outside physical robot motion), and total task duration on the $20$\,Hz physical clock.

\clearpage
\section{Per-Scene Breakdown of Zero-Shot Unseen Tabletop Evaluation}
\label{app:zeroshot_detail}

\cref{tab:zeroshot_per_scene} reports per-condition and per-scene joint (interaction + physical placement) completion across all $62$ paired zero-shot episodes in \cref{tab:zeroshot}: two counterfactual thermal sensor conditions ($10$ paired episodes each on identical initial RGB frames) and seven unseen recombined dialogue + pick-and-place tabletop scenes ($6$ seeds each). In \emph{Counterfactual Sensor-Tool Sorting}, joint success requires autonomously invoking \texttt{query\_sensor} without duplicate polling loops, stating the sensor-consistent destination in a visible reply, and stably placing the bowl on that surface. In \emph{Unseen-Scene Dialogue + Pick-and-Place}, joint success requires emitting a non-empty visible confirmation reply with zero leaked action tokens before physical motion and stably placing the target object inside the designated receptacle. RGB-D depth backprojection enables \textsc{Fast-RUA-27B} to solve all $42/42$ unseen visual pick-and-place episodes untimed (and aids \textsc{Fast-RUA-4B} on $+90^\circ$ yaw-rotated box grasps), yet both \textsc{Fast-RUA} scales fail autonomous sensor branching ($0/20$), \textsc{Fast-RUA-4B} omits visible dialogue confirmation on elevated cabinet placement ($0/6$), and \textsc{Fast-RUA-27B} requires $44.4\text{--}78.3$\,s median time ($0.0\%$ within $15$\,s). Similarly, \textsc{CaPtain-4B} ($93.9\text{--}105.5$\,s median time) and \textsc{PEAR-27B} ($422.6\text{--}542.1$\,s median time, omitting visible dialogue replies on half of physical completions) reach $0.0\%$ within $15$\,s. \method{}-4B achieves the highest real-time ($\le 15$\,s) success across both suites in $10.2\text{--}10.5$\,s median time from pure RGB.

\begin{table}[!ht]
  \captionsetup{singlelinecheck=false}
  \caption{\textbf{Per-condition and per-scene zero-shot breakdown across unseen recombined MuJoCo tabletop scenes} ($62$ paired episodes per model) comparing paired RUAs on joint (tool/dialogue + physical placement) success and $300$-step ($15$\,s at $20$\,Hz) completion.}
  \label{tab:zeroshot_per_scene}
  \begin{center}
    {\footnotesize
    \renewcommand{\arraystretch}{1.08}
    \setlength{\tabcolsep}{0pt}
    \begin{tabular*}{\textwidth}{@{\extracolsep{\fill}}llccccc@{}}
      \toprule
      \textbf{Unseen Scene / Task} & \textbf{Generalization Axis} & \makecell{\textbf{\textsc{CaPtain}}\\\textbf{\textsc{-4B}}} & \makecell{\textbf{\textsc{Fast-RUA}}\\\textbf{\textsc{-4B}}} & \makecell{\textbf{\textsc{Fast-RUA}}\\\textbf{\textsc{-27B}}} & \makecell{\textbf{\textsc{PEAR}}\\\textbf{\textsc{-27B}}} & \makecell{\textbf{\method{}}\\\textbf{-4B}} \\
      \midrule
      \multicolumn{7}{@{}l@{}}{\emph{Counterfactual Sensor-Tool Sorting ($20$ paired episodes, $60^\circ\text{C}$ threshold on identical initial RGB frames)}} \\
      \hspace{0.3em}Bowl $\to$ Stove ($24^\circ\text{C}$) & Sensor query, cold branch & 60.0\% ($6/10$) & 0.0\% ($0/10$) & 0.0\% ($0/10$) & \textbf{90.0\%} ($9/10$) & \textbf{90.0\%} ($9/10$) \\
      \hspace{0.3em}Bowl $\to$ Plate ($185^\circ\text{C}$) & Sensor query, hot branch & \textbf{80.0\%} ($8/10$) & 0.0\% ($0/10$) & 0.0\% ($0/10$) & 70.0\% ($7/10$) & \textbf{80.0\%} ($8/10$) \\
      \hspace{0.3em}\emph{Suite No-Limit / $\le 15$\,s} & $20$ paired episodes & 70.0\% / 0.0\% & 0.0\% / 0.0\% & 0.0\% / 0.0\% & 80.0\% / 0.0\% & \textbf{85.0\% / 85.0\%} \\
      \hspace{0.3em}\emph{Suite Median Time ($\downarrow$)} & $20$\,Hz task clock & 105.5\,s & 17.9\,s & 78.3\,s & 422.6\,s & \textbf{10.5\,s} \\
      \midrule
      \multicolumn{7}{@{}l@{}}{\emph{Unseen-Scene Dialogue + Pick-and-Place ($42$ paired episodes across $7$ recombined scenes, $6$ seeds each)}} \\
      \hspace{0.3em}Yellow Bowl $\to$ Plate & Light-wood, unseen bowl & \textbf{100.0\%} ($6/6$) & 83.3\% ($5/6$) & \textbf{100.0\%} ($6/6$) & 50.0\% ($3/6$) & \textbf{100.0\%} ($6/6$) \\
      \hspace{0.3em}White Bowl $\to$ Cabinet Top & Rustic, 3D elevation & \textbf{100.0\%} ($6/6$) & 0.0\% ($0/6$) & \textbf{100.0\%} ($6/6$) & 33.3\% ($2/6$) & \textbf{100.0\%} ($6/6$) \\
      \hspace{0.3em}Porcelain Mug $\to$ Plate & Dark-wood, distractor & \textbf{100.0\%} ($6/6$) & 83.3\% ($5/6$) & \textbf{100.0\%} ($6/6$) & 50.0\% ($3/6$) & \textbf{100.0\%} ($6/6$) \\
      \hspace{0.3em}Soup Can $\to$ Basket & Cluttered living-room & 33.3\% ($2/6$) & \textbf{100.0\%} ($6/6$) & \textbf{100.0\%} ($6/6$) & 50.0\% ($3/6$) & 83.3\% ($5/6$) \\
      \hspace{0.3em}White Bowl $\to$ Stove & Marble, flat burner & \textbf{100.0\%} ($6/6$) & 83.3\% ($5/6$) & \textbf{100.0\%} ($6/6$) & 50.0\% ($3/6$) & \textbf{100.0\%} ($6/6$) \\
      \hspace{0.3em}Dressing Bottle $\to$ Basket & Low table, $5$ distractors & 66.7\% ($4/6$) & \textbf{100.0\%} ($6/6$) & \textbf{100.0\%} ($6/6$) & 0.0\% ($0/6$) & 83.3\% ($5/6$) \\
      \hspace{0.3em}Macaroni ($+90^\circ$) $\to$ Basket & $+90^\circ$ rotated box & 66.7\% ($4/6$) & \textbf{100.0\%} ($6/6$) & \textbf{100.0\%} ($6/6$) & 50.0\% ($3/6$) & 66.7\% ($4/6$) \\
      \hspace{0.3em}\emph{Suite No-Limit / $\le 15$\,s} & $42$ paired episodes & 81.0\% / 0.0\% & 78.6\% / 23.8\% & \textbf{100.0\%} / 0.0\% & 40.5\% / 0.0\% & 90.5\% / \textbf{85.7\%} \\
      \hspace{0.3em}\emph{Suite Median Time ($\downarrow$)} & $20$\,Hz task clock & 93.9\,s & 16.4\,s & 44.4\,s & 542.1\,s & \textbf{10.2\,s} \\
      \bottomrule
    \end{tabular*}%
    }
  \end{center}
\end{table}

\end{document}